%% file: 01-main.tex
\documentclass[letterpaper]{article} 
\usepackage[preprint]{aaai2027} 
\usepackage[hyphens]{url} 
\usepackage{graphicx} 
\usepackage{natbib} 
\usepackage{caption} 
\usepackage{amsmath}
\usepackage{amssymb}
\usepackage{booktabs}
\usepackage{multirow}
\usepackage{tabularx}

\title{WANDER: Bridging Human \underline{W}orkflow and \underline{A}utomated Computer Use via \underline{N}aturalistic \underline{D}emonstrations and \underline{E}nhanced \underline{R}etrieval}
\author{Yaopeng Yang\setcounter{footnote}{-1}\protect\thanks{Contact Yaopeng Yang at 602025320022@smail.nju.edu.cn.}, Chuanyi Li\textsuperscript{*}, Jun Jin\textsuperscript{\textdagger}, Zhenxi Gao\textsuperscript{\textdagger}, Hongli Lin, Lei Zhang, Bin Luo}
\affiliations{
Nanjing University, Nanjing, China\\
\textsuperscript{\textdagger}These authors contributed equally.\qquad \textsuperscript{*}Corresponding author.
}

\begin{document}

\maketitle

\begin{abstract}
Computer-use agents (CUAs) hold great promise for automating complex desktop workflows by leveraging human demonstrations; however, existing approaches typically collect and curate demonstrations for known target tasks, which limits reuse and demands deliberate user effort. We propose \textbf{WANDER}, which distills naturalistic, task-agnostic traces from human real activities into reusable \textbf{Action Units (AUs)}---typed, parameterized fragments whose Unit Trees retain alternative execution paths for the same intent and whose transition statistics encode how humans chain subgoals across longer workflows. Under state-aware advisory control, dual-channel retrieval matches AUs to the current state and inferred subgoal while using observed AU transitions as a sequential prior, enabling the agent to compose these units for tasks unseen during collection and streamline multi-step execution. On OSWorld and SCUBA, WANDER raises success by up to 13.2 percentage points and cuts average completion steps by up to 9.2, with the largest relative gain on cross-application tasks, approaching task-exactly demonstrations without any target-task exposure.
\end{abstract}

\section{Introduction}
\label{sec:introduction}

The rapid evolution of Multimodal Large Language Models (MLLMs)~\cite{chen2024internvl,bai2025qwen2} toward agentic capabilities~\cite{team2026kimi} has established Computer Use Agents (CUAs)~\cite{openai2026aoperator,qin2025uitars,wang2025opencua} at the forefront of native desktop workflow automation. These agents are typically designed to operate computers by leveraging the model's visual understanding and planning capabilities, and by generating code for atomic GUI actions such as clicking and typing.

\begin{figure}[!t]
  \centering
  \includegraphics[width=\columnwidth]{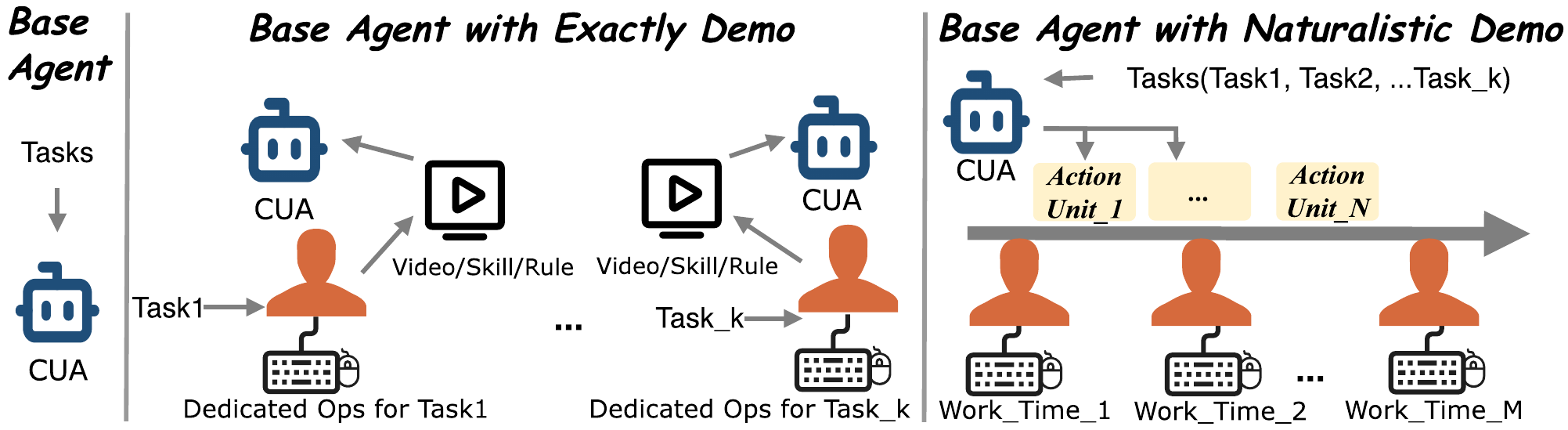}
  \caption{Conceptual comparison of three computer-use agent settings. Exactly matched demonstrations provide task-specific operations, while WANDER distills naturalistic human work sessions into reusable Action Units that can be retrieved and composed across tasks.}
  \label{fig:wander-concept}
\end{figure}

Leveraging human demonstrations is a natural remedy with proven effectiveness~\cite{chen2026cuaskill,openai2026bcodexrecordreplay,wang2024awm,dai2025scuba}, yet the prevailing paradigm suffers from three core limitations. First, demonstrations are collected for specific, known tasks and transfer poorly once the application context or task structure departs from the recorded examples. Second, they require deliberate recording effort on the fly, which is highly inconvenient, disrupts normal usage, and caps the scale and diversity of the resulting memory. Third, and most critically for long-horizon work, demonstrations are stored as flat, task-local trajectories that capture how to finish one task but not how subgoals chain into longer workflows, leaving the agent to re-plan from scratch across many steps. The naturalistic traces users already produce during everyday computer use avoid these problems in principle—encoding efficient paths, application conventions, recovery strategies, and the sequential structure of longer workflows—but distilling such noisy, task-agnostic data into guidance for tasks it was never collected for remains an open challenge.

We introduce WANDER, which bridges real human workflows and agent execution by distilling recorded traces into reusable \textbf{Action Units (AUs)} retrieved as procedural guidance at runtime, addressing the three limitations in turn. First, to overcome task-specificity, each AU is a typed, parameterized representation of a recurring intent: abstract pre- and postconditions and a Unit Tree consolidate the alternative execution paths observed across sessions for one subgoal—for instance, "change the text color" unifies selecting a preset, typing a hex code, or entering RGB values across applications, while parameterizing the color value and target element—so the same memory serves previously unseen tasks. Second, to remove the recording burden, WANDER captures traces transparently in the background during ordinary use and denoises them (discarding accidental clicks, quick-undo pairs, and interruptions) without any deliberate user effort. Third, WANDER augments the AU base with retrieval through two AU-based channels supplying the longer workflow-level structure that flat demonstrations lack. 

At runtime, The \textbf{State--intent channel} retrieves AUs whose intents match the next subgoal inferred from the current screen and execution history under the user instruction. The \textbf{AU-transition channel} asks which AUs historically follow the AU just used, providing workflow continuations drawn from how humans actually proceed in real desktop sessions---this sequential prior helps the agent avoid redundant re-planning and navigate longer workflows more efficiently. Crucially, WANDER does \emph{not} require the base agent to follow any AU rigidly. A lightweight \textbf{reflection module} monitors execution after each step and renders a discrete control status---e.g., \texttt{au\_continue} when the active path still matches the screen, \texttt{au\_blocked} when a grounding error causes a recoverable deviation, or \texttt{au\_failed} when the current AU is mismatched and a fresh retrieval is preferable---ensuring that the AU base remains a source of \emph{structured suggestions}, not a policy constraint: the base agent retains full autonomy to adopt, abandon, or resume AU guidance at any decision point.

Under matched settings, task-agnostic WANDER yields consistent improvements across both OSWorld (Xie et al. 2024) and SCUBA (Dai et al. 2025), boosting success rates by up to 13.2 percentage points and reducing average completion steps by up to 9.2—notably allowing WANDER at a 50-step budget to surpass the baseline's performance at 100 steps. These gains are most pronounced on cross-application tasks, achieving a relative improvement of 12.59\% and approaching the performance of task-aligned demonstrations without any task-specific data collection. Our main contributions are as follows:
\begin{itemize}
\item We propose an AU-memory construction pipeline that grounds, denoises, segments, and parameterizes naturalistic traces into AUs with Unit Trees and cross-AU transition statistics, enabling reuse on previously unseen tasks without task-specific collection.
\item We propose a dual-channel retrieval mechanism (state–intent and AU-transition) with state-aware advisory control that supplies both immediate procedural guidance and the sequential structure for long-horizon workflows, while preserving full agent autonomy.
\item We conduct extensive and matched evaluations on OSWorld and SCUBA, showing consistent gains in success rate and execution efficiency—largest on cross-application, long-horizon tasks—supplemented by analyses of AU quality, cross-trace recomposition, data scaling, and component ablations.
\end{itemize}

\section{Method}

\subsection{Definition and Scope}

We consider a computer-use setting where an agent executes task instructions over real desktop interfaces~\cite{agashe2025agents,qin2025uitars}. At each timestep $t$, the agent observes a screen state $s_t$ and emits a GUI action $a_t \in \mathcal{A}$, where $\mathcal{A}$ includes click, type, scroll, drag, or command-line interfaces. A \emph{naturalistic demonstration} is a trajectory $\tau_i = (e_1, \ldots, e_{|\tau_i|})$ recorded from real user activity. Given a corpus of such demonstrations $\mathcal{D} = \{\tau_i\}_{i=1}^{N}$ and a pretrained base agent $\pi_\theta$, the objective of WANDER is to construct an external workflow memory
\begin{equation}
\label{eq:workflow-memory}
\mathcal{M} = \bigl(\mathcal{U},\; \Gamma,\; \mathcal{I}\bigr),
\end{equation}
where $\mathcal{U}$ is a set of Action Units, $\Gamma$ is a transition table recording cross-AU sequential regularities, and $\mathcal{I}$ is a dense index over AU intents for efficient retrieval. Each Action Unit $u \in \mathcal{U}$ is a typed, parameterized workflow fragment:
\begin{equation}
\label{eq:action-unit}
u = \bigl(\iota_u,\; \bar{s}_u^{-},\; \bar{s}_u^{+},\; \Phi_u,\; \mathcal{T}_u),
\end{equation}
where $\iota_u$ is an intent describing the unit's subgoal; $\bar{s}_u^{-}$ and $\bar{s}_u^{+}$ are abstract before- and after-states that generalize across application instances; $\Phi_u$ is a set of typed parameter definitions (e.g., \texttt{target\_field}, \texttt{new\_value}); $\mathcal{T}_u$ is a Unit Tree that merges alternative action paths for the same intent into a shared-prefix structure with divergent branches. The transition table $\Gamma$ records co-occurrence counts $\Gamma(u_i, u_j)$ between adjacent AUs, serving as a soft workflow prior. Our design goal is to construct an external workflow memory \(\mathcal M\) that improves the fixed base agent \(\pi_\theta\) on tasks without updating its parameters. The scope of source memory is limited to real human computer activity; agent-generated rollouts and synthetic interaction traces are outside the scope of this work.

\begin{figure*}[t]
\centering
\includegraphics[width=0.96\textwidth]{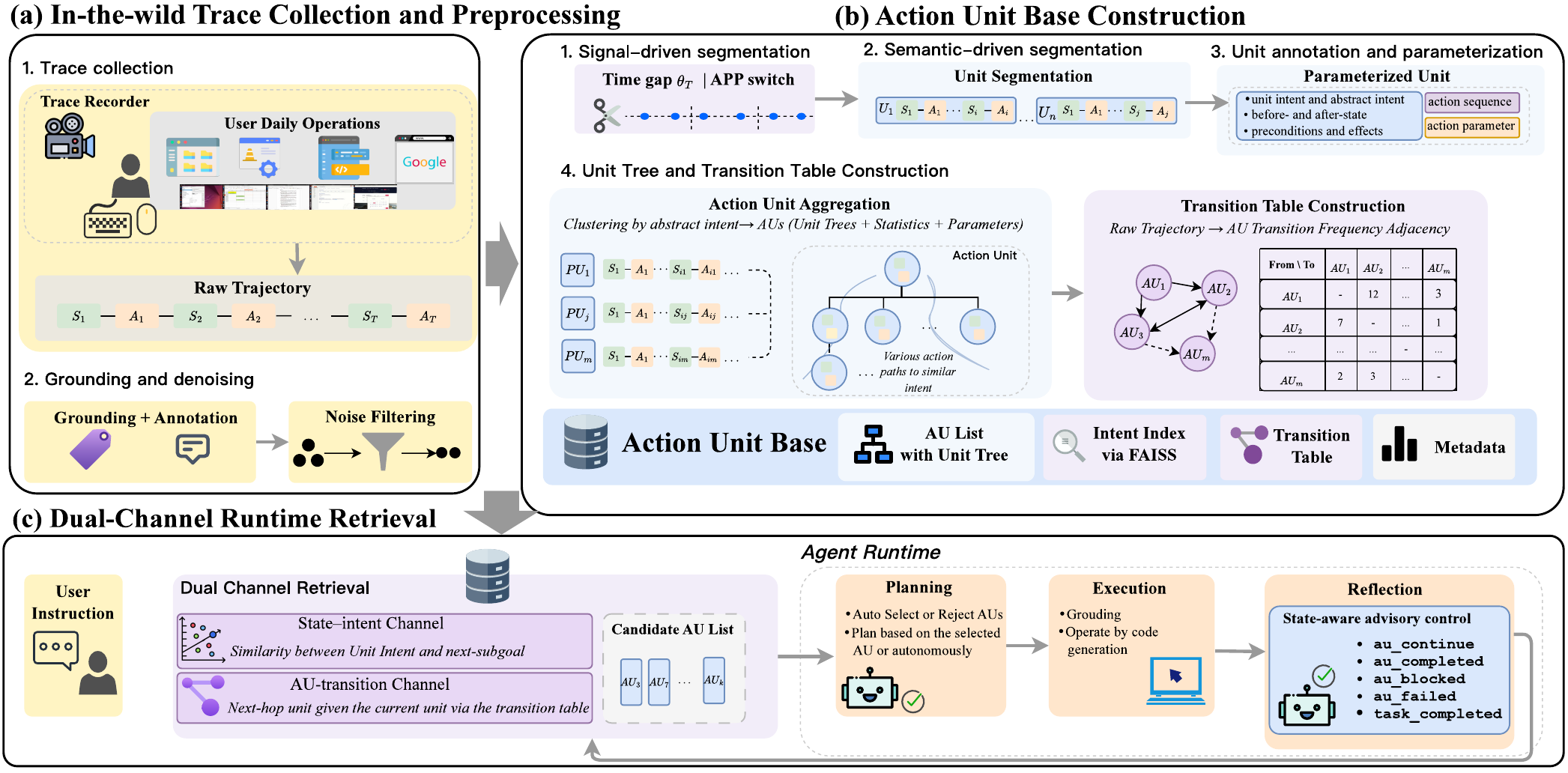}
\caption{Overview of WANDER. (a) Naturalistic user activity is recorded, grounded, annotated, and denoised. (b) Grounded traces are segmented into intent-coherent units, annotated and parameterized, and aggregated into Unit Trees and a transition table; the AU base stores these structures with an intent index and provenance metadata. (c) At runtime, dual-channel retrieval proposes candidate AUs for state-aware selection, execution, and reflection.}
\label{fig:wander-overview}
\end{figure*}

\subsection{In-the-wild Trace Collection and Preprocessing}
\label{sec:trace-preprocess}
As illustrated in Figure~\ref{fig:wander-overview} (a), WANDER begins with a corpus of trajectories recorded from real user activity, which we term \emph{naturalistic traces}. These traces capture how users \emph{actually} operate computers---efficient execution paths and failure-recovery strategies, alongside incidental actions, accidental clicks, and exploration detours.

\paragraph{Trace collection.}
A lightweight background recorder captures screenshots before and after each action, low-level event metadata (e.g., mouse clicks, keyboard input), window context (e.g., window title, browser URL), and timestamps. Consecutive scroll and typing events are merged.

\paragraph{Grounding and denoising.}
Raw coordinates and key codes are converted into natural-language descriptions---e.g., a click at $(532, 418)$ in screenshot becomes ``click the \emph{Ship to} input field''. Each step also receives before- and after-state descriptions, preconditions, and observable effects. A set of denoising rules then removes prevalent noise---ineffective clicks with no visual change, quick-undo pairs (Ctrl+Z), notification interruptions, and rage clicks---while preserving genuine exploratory behavior (see Appendix~D.2 for the full event schema and Appendix~D.3 for the detailed rule set).

\subsection{Action Unit Base Construction}
\label{sec:au-base}

Grounding and denoising produce interpretable event sequences whose reusable procedural boundaries and cross-session correspondences remain unknown. WANDER first converts each trajectory into intent-level units and then annotates and abstracts each unit into a parameterized instance. Semantically equivalent instances are subsequently aggregated into an Action Unit base that captures reusable procedures and their sequential relationships.

\paragraph{Signal-driven and semantic-driven segmentation.}
Each trajectory is first divided into candidate segments using boundary signals computed between adjacent events. The boundary score combines two signals with decreasing strength: temporal gaps exceeding $\theta_T$ and application switches. While these signals efficiently identify coarse context shifts, the semantic intent of the enclosed actions determines the final unit boundaries. An MLLM therefore connects and refines each candidate segment into intent-coherent units: actions collectively realizing one subgoal---e.g., select-all $\to$ delete $\to$ type for replacing field content---form one unit, while a single action completing a subgoal independently remains standalone. This stage outputs concrete units.

\paragraph{Unit annotation, abstraction, and parameterization.}
Each concrete unit is then processed by an MLLM into a structured, reusable representation: the model derives the unit's intent, preconditions, effects, and concrete before- and after-states, then abstracts session-specific details into generalized states (e.g., convert intent to abstract intent) and typed parameters (e.g., ``click the \emph{Ship to} input field'' becomes ``click $\langle\texttt{target\_field}\rangle$''). The resulting parameterized unit instance preserves an executable action sequence and its applicability conditions while exposing semantic equivalence across sessions, applications, and concrete values.

\paragraph{Unit Tree and Transition Table construction.}
Parameterized unit instances collected across different users, time periods, and interaction sessions may express the same procedural intent while following different execution paths. WANDER therefore groups instances with compatible unit types and abstract applicability states, and clusters their intent embeddings using average-linkage agglomerative clustering with threshold $\theta_{\text{cluster}}$. The action sequences within each cluster are merged into a Unit Tree $\mathcal{T}_u$: actions are matched by type and semantic similarity under $\theta_{\text{action}}$, repeated paths and common prefixes share nodes and accumulate source counts, and divergent suffixes form separate branches with every observed endpoint retained as a valid termination. Consolidating repeated paths suppresses session-specific redundancy during retrieval, while the branching structure allows the agent to retrieve a complete execution path and retain alternative strategies observed across sessions.

An Action Unit uses a Unit Tree with action sequences and parameters to capture how a single subgoal can be executed. To recover how these subgoals compose into longer workflows, WANDER maps each trajectory $\tau$ to an AU sequence $(u_1^\tau,\ldots,u_{L_\tau}^\tau)$ and counts adjacent AU-pair occurrences:
\begin{equation}
\label{eq:au-transition-count}
\Gamma(u_i,u_j)=\sum_{\tau \in \mathcal{D}}
\sum_{k=1}^{L_\tau-1}
\mathbf{1}[u_k^\tau=u_i \wedge u_{k+1}^\tau=u_j].
\end{equation}
The resulting transition table provides likely workflow continuations after an AU is executed. Since naturalistic co-occurrences may encode both genuine procedural dependencies and incidental user habits, the table serves as a soft prior that the base agent may accept or reject according to the current task and screen state.

\subsection{Dual-Channel Runtime Retrieval}
\label{sec:retrieval}
At each decision point, WANDER can retrieve AU guidance for the base agent through two complementary channels that answer different questions. Channel~1 asks \emph{which human operations are applicable for reference in the current screen state and task context?} Channel~2 asks \emph{after the operation just performed, what did humans typically do next?}

\paragraph{Channel~1: State--intent retrieval.}
The agent first predicts its next subgoal from the user instruction, current screenshot, and execution history. The instruction and predicted subgoal are jointly embedded and matched against AU intents $\mathcal{I}$. Each result returns the top-$K_1$ corresponding AUs' intents, abstract before-states, parameter schemas, and Unit Trees, allowing the agent to assess their applicability and select an executable path for the current context.

\paragraph{Channel~2: AU-transition retrieval.}
When an AU $u_{\text{prev}}$ is completed, WANDER queries the corresponding row $\Gamma(u_{\text{prev}}, \cdot)$ of the AU-transition table, ranks successor AUs by their observed transition counts, and returns the top-$K_2$. This channel uses successor relations observed in real human traces to suggest which AUs are likely to follow the completed AU.

\paragraph{State-aware advisory control.}
To preserve the distinct semantics of the two retrieval signals, channel~1 and channel~2 candidates are labeled as ``applicable operations in the current state'' and ``frequent next operations,'' respectively; before being merged for the base agent to select one.

Rather than requiring the agent to follow any AU rigidly, WANDER employs a reflection module that monitors the agent's execution relative to the active AU after each step. Given the current screenshot, the active AU's expected states, and the trajectory so far, the module outputs a discrete control status: \texttt{au\_continue} (the active path still matches the screen), \texttt{au\_completed} (the AU's goal is visibly achieved), \texttt{au\_blocked} (the AU is still correct but the error step caused a recoverable deviation---triggering a local retry rather than re-retrieval), \texttt{au\_failed} (no AU is active, or the current AU is mismatched and a fresh retrieval is preferable), or \texttt{task\_completed}. By continuously comparing the GUI state with the active AU's expected states, the controller continues validated guidance, locally repairs recoverable deviations, and returns control to the base agent when the AU no longer applies, preventing stale retrievals or grounding errors from cascading through the task.

\section{Experiments}
\label{sec:experiments}

\subsection{Experimental Settings}
\label{sec:experimental-settings}

\textbf{Key Experimental Parameters.}
Following cognitive models of task-switching in human--computer interaction~\cite{card1983psychology,altmann2014control}, signal-driven segmentation uses a temporal-gap threshold of $\theta_T=60\text{s}$. The open-source MLLM Kimi-K2.5~\cite{team2026kimi} handles all preprocessing and annotation. Intent-similarity clustering uses $\theta_{\text{cluster}}=0.82$ to merge closely aligned unit instances while preserving distinct intents, and Unit Tree construction uses $\theta_{\text{action}}=0.85$ to share equivalent action prefixes while keeping alternative procedures in separate branches. We generate embeddings with Qwen3-Embedding-8B~\cite{qwen3embedding} and index them using FAISS~\cite{johnson2019billion}. At runtime, Channel~1 retrieves the top $K_1=8$ candidates to cover multiple state-applicable operations, whereas Channel~2 retrieves the top $K_2=2$ successors to limit weak candidates suggested solely by transition frequency. All hyperparameter settings and their sensitivity analysis are detailed in Appendix~E.

\textbf{Benchmark and Baselines.}
We evaluate all 361 non-Google-Drive tasks in our frozen OSWorld version~\cite{xie2024osworld} and all 300 tasks in SCUBA's computer-use setting~\cite{dai2025scuba}. The \textbf{outcome metric} is task success rate and \textbf{efficiency metric} is average completion steps (ACS)~\cite{hu2026toolcua}. Every configuration is run three times and we report the mean. Following the convention, we set the maximum step budget to 100 for OSWorld and 50 for SCUBA.

We choose Agent-S3 (w/o bBoN)~\cite{gonzalezpumariega2025agents3} as our baseline (base agent), because it is a strong, popular, and modular computer-use scaffold whose explicit planning and reflection stages provide well-defined integration points for AU retrieval and state-aware control. So our \textbf{matched comparisons} use the same base agent with different external/no-memory configurations. For model configuration, we follow Agent-S3 in decoupling the planning and reflection backbone from the grounding model. Since AUs affect only the former, we vary the backbone while fixing UI-TARS-7B-SFT~\cite{qin2025uitars} as the grounding model across all configurations.
\begin{table*}[t]
\centering
\small
\setlength{\tabcolsep}{4pt}
\begin{tabularx}{\textwidth}{@{}>{\raggedright\arraybackslash}m{0.17\textwidth}>{\raggedright\arraybackslash}m{0.13\textwidth}>{\raggedright\arraybackslash}m{0.22\textwidth}>{\raggedright\arraybackslash}X>{\raggedright\arraybackslash}m{0.20\textwidth}@{}}
\toprule
External memory & Task exposure & Memory source & Environment alignment & Role in comparison \\
\midrule
OSWorld task-agnostic AU
& Hidden
& A recurring activity selected by the participant's own work
& OS and app families aligned with OSWorld
& Naturalistic AU-memory condition \\
OSWorld task-aligned AU
& Target tasks or variant
& Benchmark tasks
& OS and apps aligned with OSWorld
& Task-specific AU-memory reference \\
SCUBA task-agnostic AU
& Hidden
& An enterprise workflow supplied by a participant with relevant business domain experience
& Salesforce sandbox aligned with SCUBA
& Naturalistic AU-memory condition \\
SCUBA exactly-aug
& Target tasks
& A benchmark-provided human trajectory summarized as an actionable plan
& Salesforce sandbox aligned with SCUBA
& Direct demonstration-memory reference \\
\bottomrule
\end{tabularx}
\caption{Trace-collection and external-memory conditions used in the matched comparisons.}
\label{tab:memory-conditions}
\end{table*}

\textbf{Trace Collection and External-Memory Conditions.}
Table~\ref{tab:memory-conditions} separates \emph{task exposure} from \emph{environment alignment}. Task exposure records whether a target evaluation task or its controlled variant (e.g., the same objective applied to a different target object) is visible when the source memory is collected. Environment alignment records whether collection uses the same operating system, app families, or business domain as evaluation, which keeps procedures executable without revealing the downstream task. We call an AU base \emph{task-agnostic} when participants independently choose goals from recurring work while all evaluation tasks and variants remain hidden; a \emph{task-aligned} base is recorded for a provided task or controlled variant.

For the task-agnostic AU base of OS-world, participants work in an environment containing the OS and application families evaluated by OSWorld~\cite{xie2024osworld}, but independently choose activities from their existing professional routines. The benchmark categories are used to recruit participants with broad workflow coverage and to analyze the corpus after collection; they do not provide session-level goals. For the task-aligned OSWorld base, collectors receive an evaluation task or a controlled variant that preserves its objective and procedure while changing concrete values. The task-aligned base therefore provides a task-directed reference for the central task-agnostic setting.

For the task-agnostic AU base of SCUBA, because specialized Salesforce workflows rarely occur in general desktop recordings, we construct it from role-conditioned work in a Salesforce sandbox. Participants with relevant enterprise-software experience reproduce recurring activities from CRM administration, sales operations, or customer service using synthetic records. SCUBA's high-level personas and capability taxonomy~\cite{dai2025scuba} guide participant recruitment and corpus organization, while each concrete objective and procedure comes from the participant. SCUBA also provides \textbf{exactly demo-aug}, a demonstration-memory condition that supplies a ``Similar task and experience'' plan derived from a human trajectory for an exact or similar task~\cite{dai2025scuba}. The two benchmarks therefore provide complementary external-memory comparisons: OSWorld holds the AU representation fixed and varies task exposure, while SCUBA contrasts task-agnostic AU retrieval with direct demonstration memory. See Appendix~D.1 for complete participant profiles and more details. We measure the relation between task-agnostic sessions and evaluation set in Section~\ref{sec:au-analysis}.

\subsection{Main Results}
\label{sec:main-results}

\newcommand{\gainup}[1]{#1$\uparrow$}
\newcommand{\gaindown}[1]{#1$\downarrow$}
\newcommand{\acsdown}[1]{#1$\downarrow$}
\newcommand{\acsup}[1]{#1$\uparrow$}

\begin{table*}[t]
\centering
\small
\setlength{\tabcolsep}{3.5pt}
\begin{tabular}{@{}*{7}{c}@{}}
\hline
\textbf{Method and Model} & \textbf{External Memory} & \textbf{Max Steps} & \textbf{Success (\%)} & \textbf{$\Delta$ Gain} & \textbf{ACS} & \textbf{$\Delta$ ACS} \\
\hline
\multicolumn{7}{c}{\textit{OSWorld}} \\
\hline
CoAct-1 & -- & 150 & 60.8 & -- & -- & -- \\
OS-Symphony + GPT-5 & -- & 50 & 65.8 & -- & -- & -- \\
Agent-S3 + Opus 4.5 & -- & 100 & 66.0 & -- & -- & -- \\
AnthropicAgent + Claude Sonnet 4.6 & -- & 100 & 72.1 & -- & -- & -- \\
Human~\cite{xie2024osworld}\textsuperscript{$\dagger$} & -- & -- & 72.4 & -- & -- & -- \\
\hline
Agent-S3 + GPT-5.5 + UI-TARS & -- & 50/100 & 70.1/71.8 & -- & 30.3/\,49.7 & -- \\
\quad + Qwen-3.7-Plus + UI-TARS & -- & 50/100 & 61.0/62.2 & -- & 34.5/\,53.5 & -- \\
\quad + GPT-5.2 + UI-TARS & -- & 50/100 & 59.3\,/\,62.6 & -- & 33.8\,/\,52.3 & -- \\
\cline{1-7}
WANDER + GPT-5.5 + UI-TARS & task-agnostic AU & 50/100 & 72.9\,/\,74.1 & \gainup{2.8}\,/\,\gainup{2.3} & 21.9\,/\,42.3 & \acsdown{8.4}\,/\,\acsdown{7.4} \\
\quad + Qwen-3.7-Plus + UI-TARS & task-agnostic AU & 50/100 & 66.0\,/\,68.1 & \gainup{5.0}\,/\,\gainup{5.9} & 29.8\,/\,46.6 & \acsdown{4.7}\,/\,\acsdown{6.9} \\
\quad + GPT-5.2 + UI-TARS  & task-agnostic AU & 50/100 & 64.4\,/\,68.2 & \gainup{5.1}\,/\,\gainup{5.6} & 29.4\,/\,43.1 & \acsdown{4.4}\,/\,\acsdown{9.2} \\
WANDER + GPT-5.5 + UI-TARS & task-aligned AU & 50/100 & 72.9\,/\,75.6 & \gainup{2.8}\,/\,\gainup{3.8} & 20.5\,/\,41.1 & \acsdown{9.8}\,/\,\acsdown{8.6} \\
\quad + Qwen-3.7-Plus + UI-TARS & task-aligned AU & 50/100 & 67.1\,/\,69.6 & \gainup{6.1}\,/\,\gainup{7.4} & 28.7\,/\,45.1 & \acsdown{5.8}\,/\,\acsdown{8.4} \\
\hline
\multicolumn{7}{c}{\textit{SCUBA}} \\
\hline
Claude Sonnet 4 (computer-use) & -- & 50 & 27.0 & -- & 42.0 & -- \\
Agent-S2.5 + GPT-5 & -- & 50 & 39.0 & -- & 34.2 & -- \\
Claude Sonnet 4 (computer-use) & exactly demo-aug & 50 & 47.7 & -- & 32.1 & -- \\
Agent-S2.5 + GPT-5 & exactly demo-aug & 50 & 40.4 & -- & 34.4 & -- \\
\hline
Agent-S3 + GPT-5.5 + UI-TARS & -- & 50 & 60.4 & -- & 36.4 & -- \\
\quad + Qwen-3.7-Plus + UI-TARS & -- & 50 & 38.1 & -- & 41.2 & -- \\
Agent-S3 + GPT-5.5 + UI-TARS & exactly demo-aug & 50 & 77.5 & \gainup{17.1} & 32.1 & \acsdown{4.3} \\
\quad + Qwen-3.7-Plus + UI-TARS & exactly demo-aug & 50 & 52.4 & \gainup{14.3} & 37.3 & \acsdown{3.9} \\
\cline{1-7}
WANDER + GPT-5.5 + UI-TARS & task-agnostic AU & 50 & 73.6 & \gainup{13.2} & 31.2 & \acsdown{5.2} \\
\quad + Qwen-3.7-Plus + UI-TARS & task-agnostic AU & 50 & 49.2 & \gainup{11.1} & 36.5 & \acsdown{4.7} \\
\hline
\end{tabular}
\caption{Main results on OSWorld and SCUBA. For each benchmark, the top block lists selected published and official-leaderboard results as references for contextualizing WANDER's standing; the two blocks below report controlled comparisons between Agent-S3 and WANDER under matched backbones and step budgets. \textsuperscript{$\dagger$}Human performance is reported on the original 369-task OSWorld benchmark.}
\label{tab:main-results}
\end{table*}

\textbf{Workflow retrieval improves task success and execution efficiency across model capabilities and step budgets.}
Table~\ref{tab:main-results} summarizes the main results. On OSWorld at 50 steps, WANDER (GPT-5.2 + UI-TARS, task-agnostic) achieves 64.4\%, already surpassing the base agent's 100-step result (62.6\%)---structured workflow retrieval allows the agent to accomplish more with half the step budget. At the matched 100-step budget, WANDER further reaches 68.2\%, a +5.6-point improvement over the baseline. When paired with the stronger GPT-5.5 backbone, task-agnostic retrieval still improves success by +2.3 points (74.1\%), confirming that independently collected workflow memory remains useful to a stronger model. Task-aligned retrieval reaches 75.6\% (+3.8 points), providing a reference for the additional advantage available when procedural data is recorded with prior knowledge of the target task. These success gains are accompanied by lower ACS: from 52.3 to 43.1 with GPT-5.2 and from 49.7 to 42.3 with GPT-5.5 on OSWorld, and from 36.4 to 31.2 on SCUBA.

\textbf{Exactly matched demonstrations perform better, while naturalistic demonstrations remain effective.}
Table~\ref{tab:main-results} shows the same pattern on both benchmarks. On OSWorld, WANDER built from naturalistic demonstrations improves the matched Agent-S3 + GPT-5.5 + UI-TARS base agent from 71.8\% to 74.1\% (+2.3 points), while its task-aligned AU base, constructed from exact tasks or controlled variants, reaches 75.6\% (+3.8 points). On SCUBA, Exactly-Aug reaches 77.5\% (+17.1 points), compared with 73.6\% (+13.2 points) for WANDER distilled from naturalistic demonstrations. Exactly matched demonstrations therefore offer a moderate advantage, while naturalistic demonstrations retain most of the improvement without target-specific collection. These comparisons are descriptive: the two OSWorld AU bases differ in size and composition, and the SCUBA conditions differ in both source data and memory representation.

\subsection{Ablation Results}
\label{sec:ablation}

We conduct ablations with Qwen-3.7-Plus as backbone that permits controlled, reproducible evaluation at lower cost; the main results in Table 2 confirm that WANDER's gains are consistent across both GPT-5.5 and Qwen-3.7-Plus.

\begin{table}[t]
\centering
\small
\begin{tabular}{lcc}
\hline
\multicolumn{3}{c}{\textbf{(a) Retrieval-channel ablation}} \\
Method & Success (\%) & $\Delta$ Gain \\
\hline
Baseline w/o Retrieval & 62.2 & -- \\
\quad + State--intent (Ch.\,1 only) & 65.9 & \gainup{3.7} \\
\quad + WANDER (both channels) & 68.1 & \gainup{5.9} \\
\hline
\end{tabular}
\par\medskip
\begin{tabular}{lcc}
\hline
\multicolumn{3}{c}{\textbf{(b) Component ablation}} \\
Configuration & Success (\%) & $\Delta$ Gain \\
\hline
WANDER (full) & 68.1 & -- \\
\quad w/o state-aware advisory control & 64.8 & \gaindown{3.3} \\
\quad w/o Unit Trees & 60.3 & \gaindown{7.8} \\
\quad w/o both (base agent) & 62.2 & \gaindown{5.9} \\
\hline
\end{tabular}
\caption{Ablation results on the full 361-task OSWorld evaluation set under a 100-step budget.}
\label{tab:ablation-channel}
\label{tab:ablation-repr}
\end{table}

\textbf{Retrieval-channel ablation.}
AU-transition retrieval is conditioned on a previously completed AU and therefore cannot operate as a standalone retrieval mode. Accordingly, Table~\ref{tab:ablation-channel}(a) evaluates the two channels incrementally. State--intent retrieval raises success from 62.2\% to 65.9\% (+3.7 points), and adding AU-transition retrieval further increases it to 68.1\% (+2.2 points). Full WANDER thus achieves an overall gain of 5.9 points over the no-retrieval baseline.

\textbf{Component ablation.}
Table~\ref{tab:ablation-repr}(b) compares full WANDER with two component removals and baseline. Removing state-aware advisory control reduces success from 68.1\% to 64.8\%, indicating that tracking whether AU guidance remains applicable contributes substantially to execution. In the Unit Tree ablation, retrieved units retain their action sequences but without the prefix merging and path complementarity, reaching a 1.9 points below the base agent. This performance decline occurs because unmerged units, although sharing the same intent, often omit necessary either pre- or post-actions, so the agent tends to overlook missing context or generate incomplete reasoning. Path merging remedies these individual omissions by aggregating complementary fine-grained steps into a coherent structure.

\begin{figure*}[t]
\centering
\includegraphics[width=\textwidth]{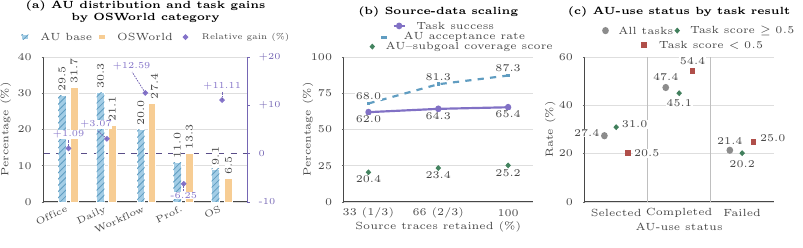}
\caption{AU distribution, category relative gains, scaling, and runtime-use diagnostics for the task-agnostic OSWorld base. (a)~Category composition of the AU base vs.\ OSWorld, with WANDER's per-category relative gain over the matched baseline shown by purple diamond markers. (b)~Task success, AU acceptance rate, and AU--subgoal coverage score at 33\%, 66\%, and 100\% of the source corpus (GPT-5.5, 93 \emph{multi\_apps} tasks). The coverage score measures the fraction of task subgoals supported by at least one usable AU. (c)~AU selection, completion, and failure rates on GPT-5.5 runs of WANDER.}
\label{fig:au-base-comparison}
\end{figure*}

\subsection{Characterizing the AU Base and Runtime Use}
\label{sec:au-analysis}
This section characterizes the AU base distribution, scaling effects, and runtime AU recomposition, along with its coverage of the original OSWorld instructions and WANDER's performance gains across various task categories.

\textbf{Naturalistic workflows guide future tasks through reusable subgoals and runtime recomposition.} Figure~\ref{fig:au-base-comparison}(a) shows that the task-hidden collection produces an AU base whose category distribution differs noticeably from the evaluation set. Although WANDER improves over the base agent in almost all categories, the per-category gains do not scale monotonically with source frequency: Workflow, despite its lower AU representation, achieves the largest relative gain of +12.59\%, demonstrating that AU-based guidance transfers effectively to complex, long-horizon, multi-application workflows. Table~\ref{tab:runtime-diag} confirms this pattern at a finer semantic level using a frozen LLM judge: no source unit is judged to duplicate a complete evaluation task, 842 of 6,237 units (13.5\%) are locally relevant to at least one task, and 158 of 361 tasks (43.8\%) have every instruction clause covered by a relevant source unit. The naturalistic corpus therefore covers reusable local task semantics even though individual traces neither reproduce the benchmark distribution nor duplicate complete evaluation tasks.

This transfer is enabled by subgoals that recur across workflows pursuing different overall objectives. Runtime provenance traces this recomposition directly. Among the 94 higher-scoring tasks that select at least two AUs, 48 (51.1\%) use a set of paths unsupported by any single source trace. Across all 123 multi-AU tasks, 95 (77.2\%) contain at least one adjacent AU transition absent from every source trace, and 407 of 540 paths with runtime bindings (75.4\%) use a value unseen in the corresponding source parameter slot. WANDER therefore constructs new workflows by recombining the provenance, order, and parameters of local procedures, while state-aware advisory control keeps each fragment conditional on the evolving application state. Case~B (Appendix~B.2) provides a step-level example.

\textbf{More source data improves coverage, while higher-scoring tasks select AUs more often with fewer AU failures.} Figure~\ref{fig:au-base-comparison}(b) reconstructs the AU base from 33\%(1/3), 66\%(2/3), and 100\% of the fixed source corpus and evaluates each scale with GPT-5.5 on the same 93 OSWorld \emph{multi\_apps} tasks. Across these scales, the AU--subgoal coverage score rises from 20.4\% to 23.4\% and 25.2\%, AU acceptance rate from 68.0\% to 81.3\% and 87.3\%, and task success from 62.0\% to 64.3\% and 65.4\%. The smaller increments from 66\% to full scale indicate diminishing returns, while the full-scale base still provides usable AU guidance for only 25.2\% of task subgoals. Figure~\ref{fig:au-base-comparison}(c) reports AU-use status over the 361 tasks by GPT-5.5. Compared with tasks scoring below 0.5, tasks scoring at least 0.5 have a higher AU selection rate across retrieval events (31.0\% vs.\ 20.5\%) and a lower \texttt{au\_failed} rate (20.2\% vs.\ 25.0\%).

\begin{table}[t]
\centering
\small
\begin{tabularx}{\columnwidth}{@{}>{\raggedright\arraybackslash}Xr@{}}
\hline
Measure & Observed Value \\
\hline
\multicolumn{2}{l}{\textit{Offline source--task coverage}} \\
Source units judged to duplicate a complete task & $0/6{,}237$ (0.0\%) \\
Source units judged relevant to $\geq$1 evaluation task & $842/6{,}237$ (13.5\%) \\
Tasks with every instruction clause covered & $158/361$ (43.8\%) \\
\hline
\multicolumn{2}{l}{\textit{Runtime recomposition}} \\
Higher-scoring multi-AU tasks requiring cross-trace recomposition & $48/94$ (51.1\%) \\
Multi-AU tasks using an unseen AU transition & $95/123$ (77.2\%) \\
Bound paths using a source-unseen value & $407/540$ (75.4\%) \\
\hline
\end{tabularx}
\caption{Source–task coverage and runtime-recomposition diagnostics for the OSWorld AU base, evaluated by a frozen LLM judge and computed directly from source provenance and runtime AU status. Details are provided in Appendix~E.}
\label{tab:runtime-diag}
\end{table}

\section{Related Work}

\textbf{Computer-Use Agents.}
Computer-use agents translate instructions and screen observations into actions. Native agents such as UI-TARS and OpenCUA learn perception, reasoning, grounding, and action prediction end-to-end~\cite{qin2025uitars,wang2025opencua}. Modular systems specialize individual stages: Agent-S1 uses external knowledge and past experience for hierarchical planning~\cite{agashe2025agents}; Agent-S3 uses a single step-level policy with reflection and optional code execution~\cite{gonzalezpumariega2025agents3}; GTA1 applies test-time selection and reinforcement learning to grounding~\cite{gta1}; and CoAct-1 combines GUI interaction with code execution~\cite{song2025coact}.

\textbf{Human Workflows as Agent Memory.}
Procedural experience can also be supplied at inference time. AWM induces textual workflows from offline examples or successful agent rollouts~\cite{wang2024awm}; SCUBA appends plans distilled from exact or similar human demonstrations~\cite{dai2025scuba}; and CUA-Skill retrieves engineered, parameterized skill graphs~\cite{chen2026cuaskill}. Recent methods further compile agent traces into executable or declarative skills~\cite{guo2026skilldisco,ni2026trace2skill}. These sources are task-matched, engineered, or agent-generated. While methods like AWM and CUA-Skill differ in procedural representation, all provide task-relevant guidance at inference. Our Exactly-Aug benchmark thus serves as a controlled SCUBA proxy for this shared principle while respecting their structural nuances.

\section{Conclusion}

We presented WANDER, a framework that distills noisy naturalistic computer-use traces into reusable Action Units and retrieves them as guidance for tasks unknown during collection. Parameterized Unit Trees, dual-channel retrieval, and state-aware advisory control enable agents to recompose workflow fragments while adapting to evolving application states. Across OSWorld and SCUBA, WANDER improves task success and efficiency across models and step budgets, approaches the performance of task-specific demonstration memory, and delivers gains of up to 13.2 points on SCUBA. These findings show that everyday human workflows provide transferable procedural knowledge for future computer-use tasks without requiring users to anticipate or demonstrate those tasks in advance.

\bibliography{References}

\end{document}


\maketitle

\renewcommand{\contentsname}{Contents}
\tableofcontents
\clearpage

\input{Content/appendix}

\bibliographystyle{aaai2027}
\bibliography{References}

%% file: Content/appendix.tex
\appendix

\section{Limitations and Future Work}
\label{sec:appendix-limitations}

\paragraph{Privacy and safety.}
Natural demonstrations may contain private documents, accounts, addresses, or credentials. The collection protocol requires participant consent, local inspection, secret redaction, and exclusion of private identifiers from released examples; the paper reports only aggregate statistics and anonymized qualitative cases. Practical deployment of this work therefore demands careful consideration of privacy and safety.

\paragraph{Collection scale and pipeline dependence.}
Our task-agnostic OSWorld corpus is collected from five participants over 20 active recording days, and the SCUBA corpus uses role-conditioned work in a sandbox; neither captures the full variation of users, organizations, and software ecosystems. Future work should examine how AU coverage and effectiveness scale across users and evolving interfaces. AU construction relies on MLLM capabilities for segmentation, annotation, and abstraction, but is not tied to a specific model. The study in Appendix~E shows that replacing Kimi-K2.5 with a more advanced model provides no obvious gains.

\paragraph{Runtime reflection.}
WANDER invokes an additional reflection call after each executed step; besides monitoring the execution status of the AU, this module predicts the next subgoal used to query AU intents. These functions not only introduce additional overhead, but inaccurate predictions may also lead to misjudged states (e.g., prematurely terminating an AU or the task) and erroneous AU retrieval. A promising future direction is to investigate the accuracy of these modules themselves and propose corresponding refined prediction mechanisms (e.g., confidence-calibrated prediction) to improve overall system reliability.

\paragraph{Comparison scope and backbone coverage.}
WANDER evaluates demonstrations after decomposing them into reusable AUs, whereas CUA-Skill~\cite{chen2026cuaskill} and Codex Record \& Replay~\cite{openai2026bcodexrecordreplay} package procedural knowledge as self-contained skills. To approximate this paradigm under a matched setting, we adopt the exactly-demonstration aug configuration in SCUBA. Reproducing these whole-workflow methods under the same agent, environment, and runtime remains infeasible, so we make no superiority claim. For our backbone evaluation, Claude is excluded because regional access constraints and the cost of repeated evaluation prevented a controlled full-scale comparison under the same protocol. Evertheless, our experiments across both Qwen and GPT models demonstrate consistent improvements with WANDER, suggesting its generalizability.

\section{Case Studies}
\label{sec:appendix-case-study}

\newcommand{\casestep}[4]{%
\footnotesize\textbf{#1}\par
\textit{Meta.} #2\par
\textit{Detailed action.} #3
&
\includegraphics[width=\linewidth]{#4}
\\[-0.1em]\midrule
}
\newcommand{\casesteplast}[4]{%
\footnotesize\textbf{#1}\par
\textit{Meta.} #2\par
\textit{Detailed action.} #3
&
\includegraphics[width=\linewidth]{#4}
\\[-0.1em]
}
\newenvironment{casetrajectory}[2]{%
\begingroup
\footnotesize
\setlength{\tabcolsep}{4pt}
\renewcommand{\arraystretch}{0.96}
\setlength{\LTpre}{0.35em}
\setlength{\LTpost}{0.35em}
\begin{longtable}{@{}>{\raggedright\arraybackslash}p{0.61\textwidth}>{\centering\arraybackslash}p{0.35\textwidth}@{}}
\caption{#1}\label{#2}\\[-0.25em]
\toprule
\textbf{Step Meta and Detailed Action} & \textbf{Screenshot} \\
\midrule
\endfirsthead
\toprule
\textbf{Step Meta and Detailed Action} & \textbf{Screenshot} \\
\midrule
\endhead
\midrule
\multicolumn{2}{r@{}}{\footnotesize\textit{Continued on the next page}}\\
\endfoot
\bottomrule
\endlastfoot
}{%
\end{longtable}
\endgroup
}

We first report two successful trajectories that expose complementary parts of WANDER. Case~A follows state-aware control across a 31-step spreadsheet task, while Case~B traces cross-session provenance and parameter rebinding in a 7-step cross-application task. Each table pairs step metadata and actions with the corresponding runtime screenshot; repeated formula-entry steps in Case~A are grouped when they follow the same AU pattern. Case~C then contrasts a WANDER success with an Agent-S3 failure and analyzes a full-system WANDER failure.

\clearpage
\subsection{Case~A: AU-Guided Spreadsheet Aggregation}
\label{sec:appendix-case-a}

\paragraph{Task.}
Instruction: ``Work out the monthly total sales in a new row called \emph{Total} and then create a line chart to show the results (x-axis be Months).'' The spreadsheet \texttt{SalesRep.xlsx} contains sales-rep names in rows~2--11 and months Jan--Jun in columns~B--G.

\paragraph{Outcome.}
WANDER completes the task in 31 steps with a score of~1.0. Four AUs guide construction of the Total row, selection of the chart range, chart insertion, and chart configuration, while the base agent handles decisions at subgoal boundaries.

\begin{casetrajectory}{Case study for LibreOffice Calc aggregation. (ID: 0a2e43bf-b26c-4631-a966-af9dfa12c9e5)}{tab:case-a-trajectory}
\casestep{Step~1: free planning before AU guidance}
{No AU is active; application: LibreOffice Calc; target workbook: \texttt{SalesRep.xlsx}.}
{Observe the sales table, identify row~12 as the first empty row below the data, and click cell~A12 to start the Total row.}
{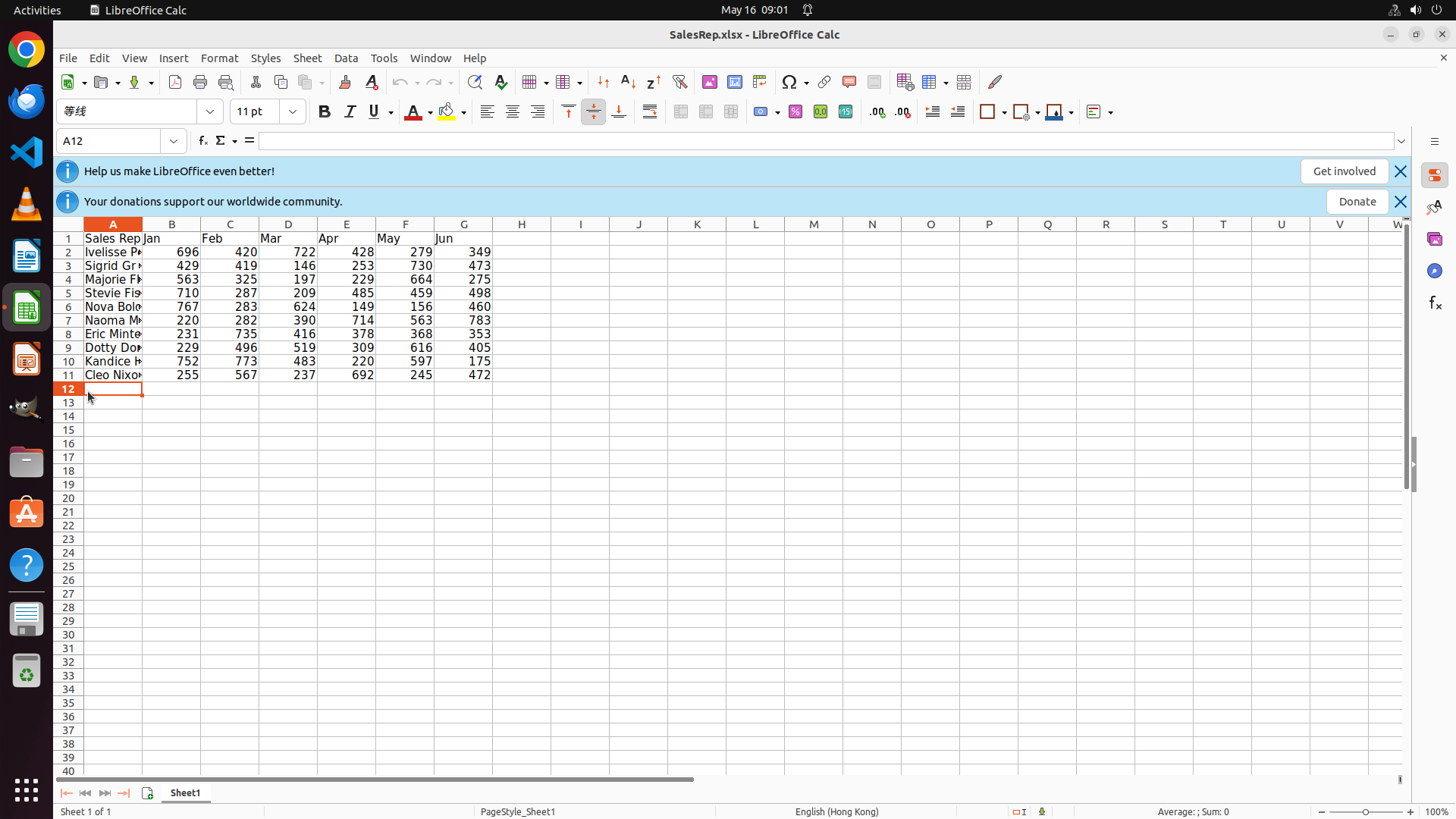}
\casestep{Step~2: retrieve after a no-AU state}
{The prior turn had no active AU, so control reports \texttt{au\_failed} and requests fresh retrieval. State--intent retrieval selects AU~\texttt{00367}, \texttt{path\_010}; bindings include \texttt{summary\_start\_cell=A12}, \texttt{summary\_label=Total}, and parameterized SUM ranges.}
{Adopt the retrieved totals-row procedure: start from A12, enter the summary label, and prepare to fill monthly formulas across the row.}
{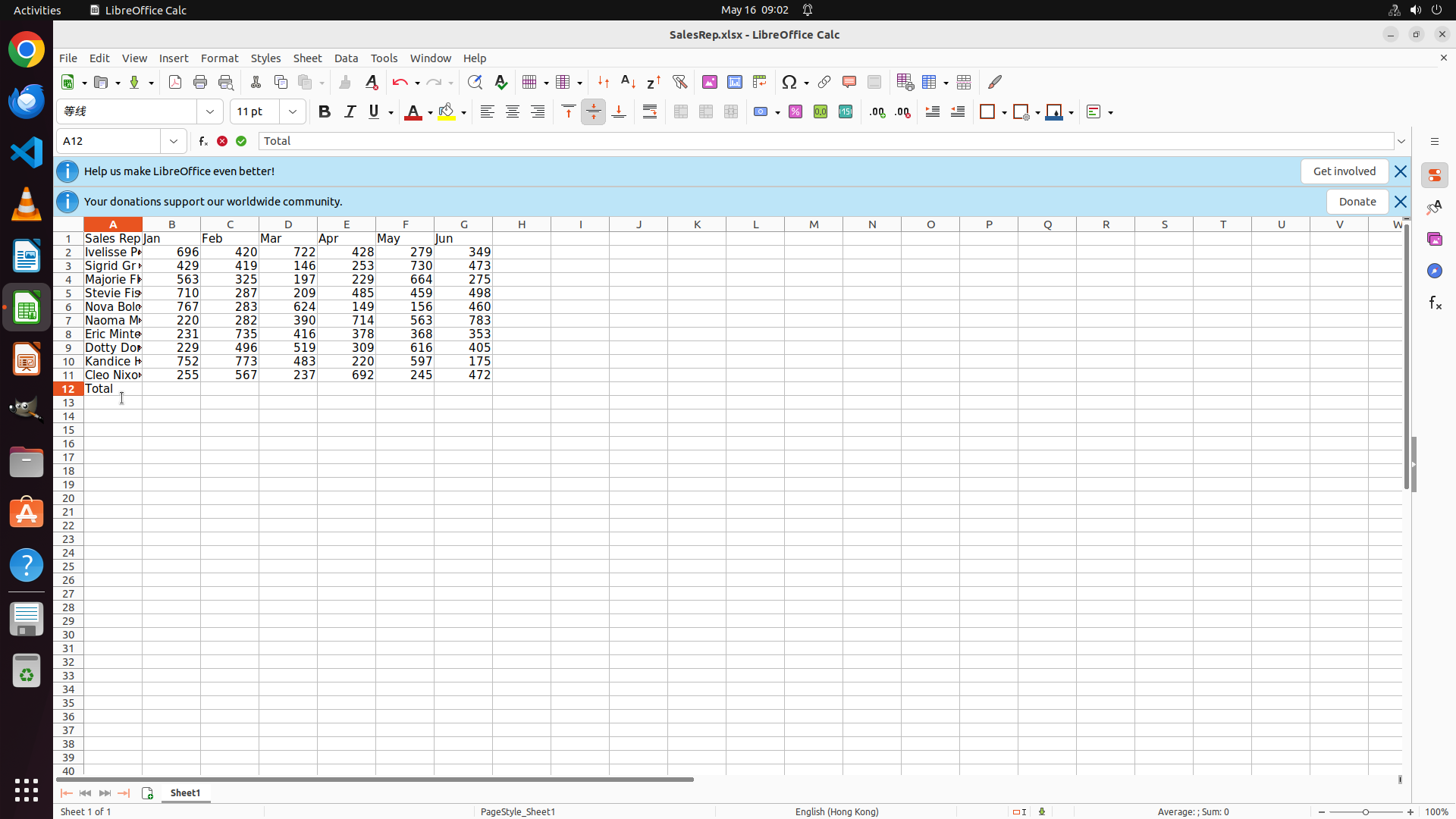}
\casestep{Steps~3--5: monitor normal progress}
{Control status: \texttt{au\_continue}; active AU: \texttt{00367}. The observed label, cell focus, and January formula remain consistent with the AU's expected states.}
{Type ``Total'' in A12, press Tab to move to B12, and enter \texttt{=SUM(B2:B11)} for the January total.}
{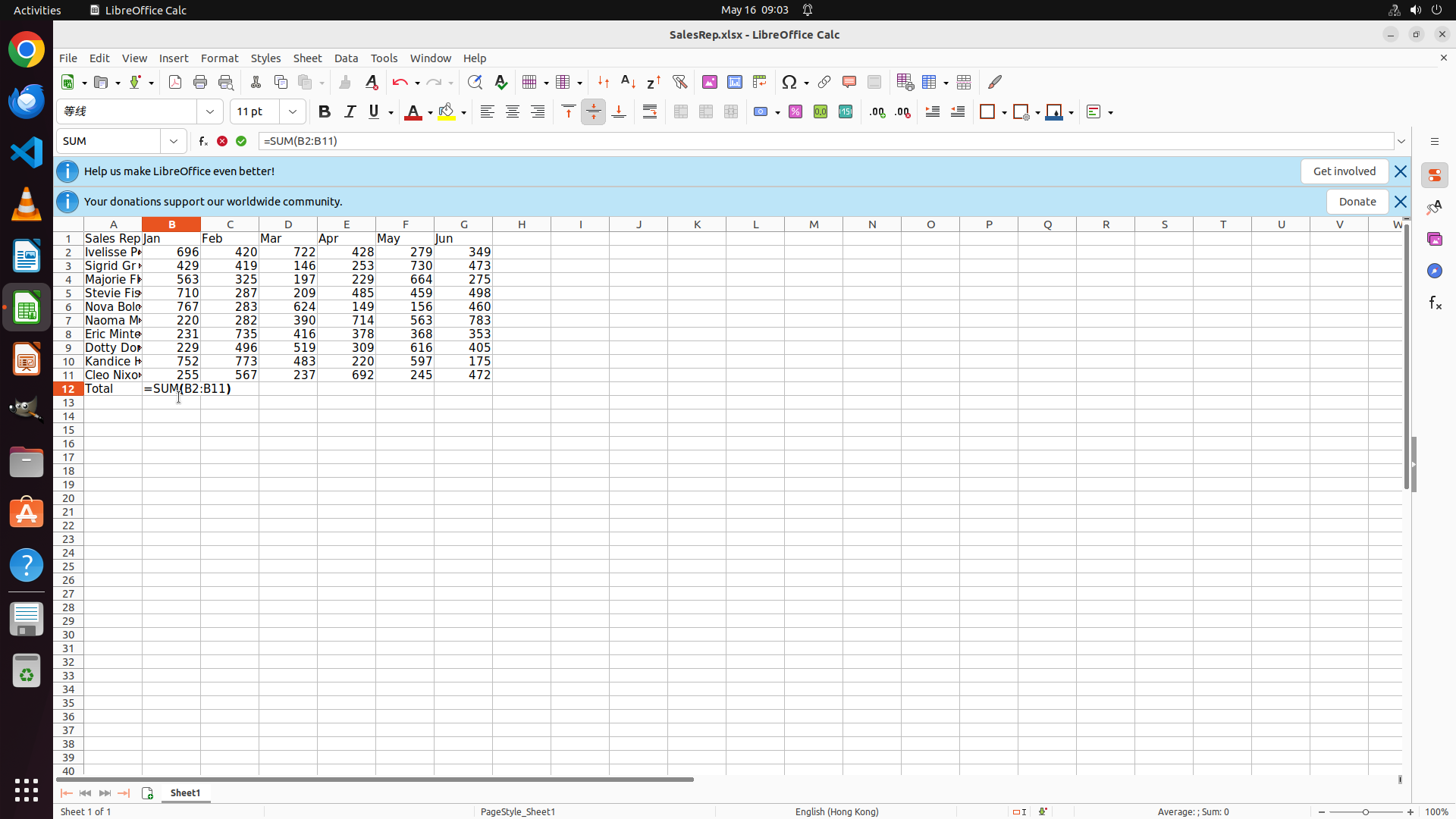}
\casestep{Step~6: detect a recoverable deviation}
{Control status: \texttt{au\_blocked}. B12 is committed, but LibreOffice moves the active cell to A13 instead of the expected C12. The totals AU is still semantically correct.}
{Keep AU~\texttt{00367} active and issue a local recovery target rather than abandoning it or running retrieval again.}
{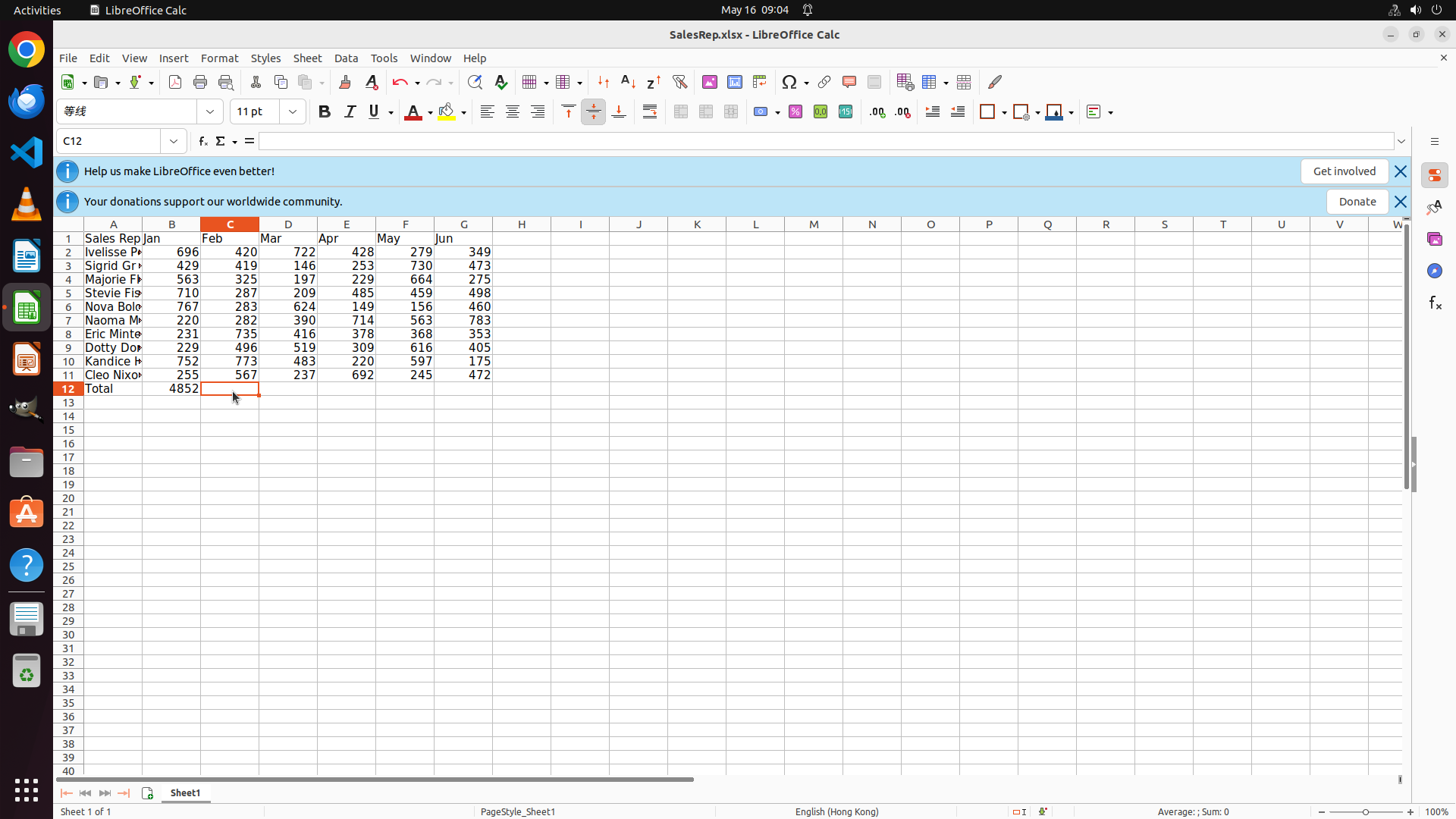}
\casestep{Step~7: recover inside the AU}
{After the recovery click, control returns to \texttt{au\_continue}; intended next cell: C12.}
{Click C12 to restore the expected state and continue by entering the February SUM formula under the same AU and path.}
{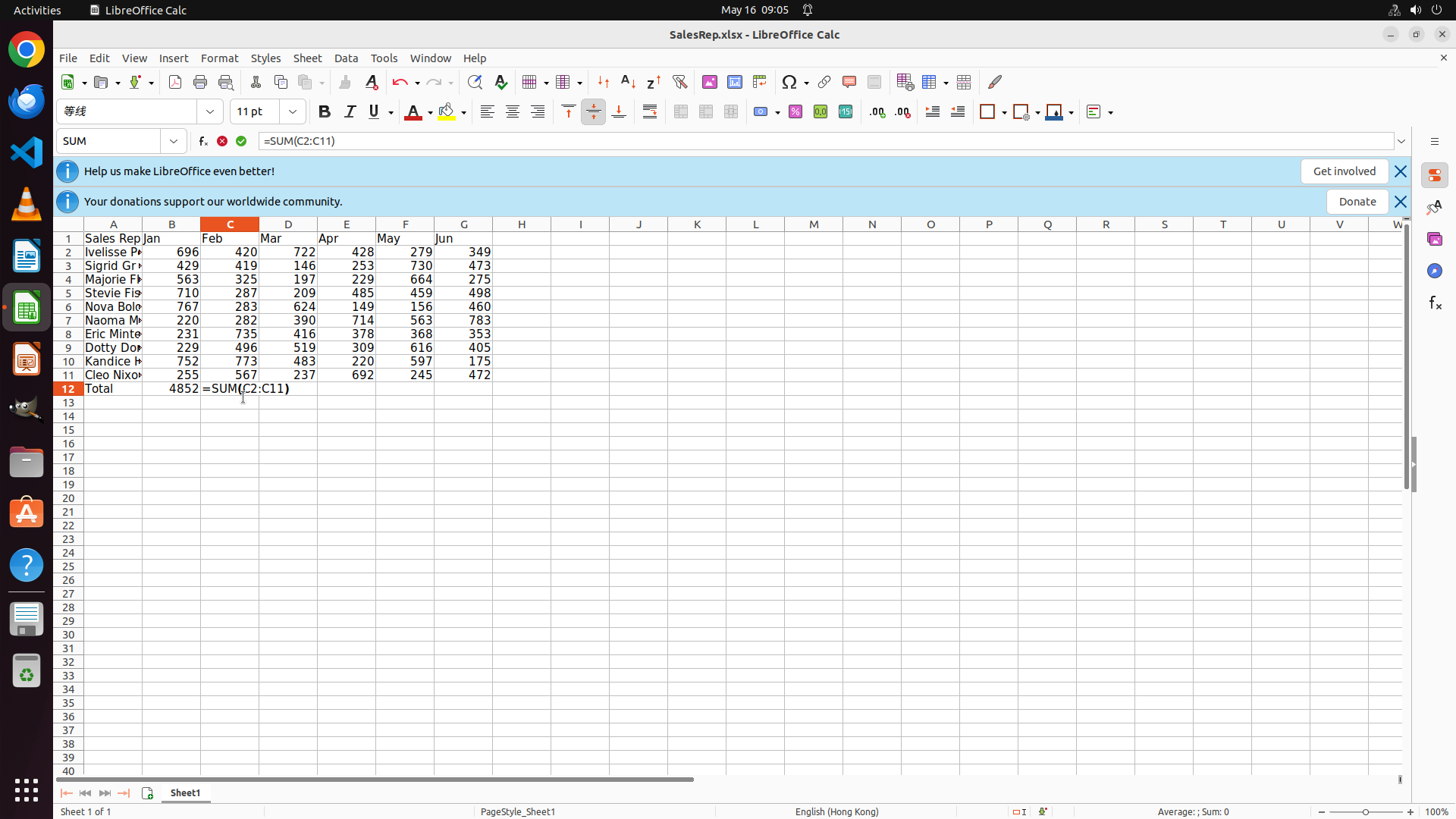}
\casestep{Steps~8--20: continue through the Total row}
{Control repeatedly returns \texttt{au\_continue}; active AU remains \texttt{00367} while the parameterized formula pattern advances across month columns.}
{Fill C12--G12 with \texttt{=SUM(C2:C11)} through \texttt{=SUM(G2:G11)}, completing monthly totals for Jan--Jun.}
{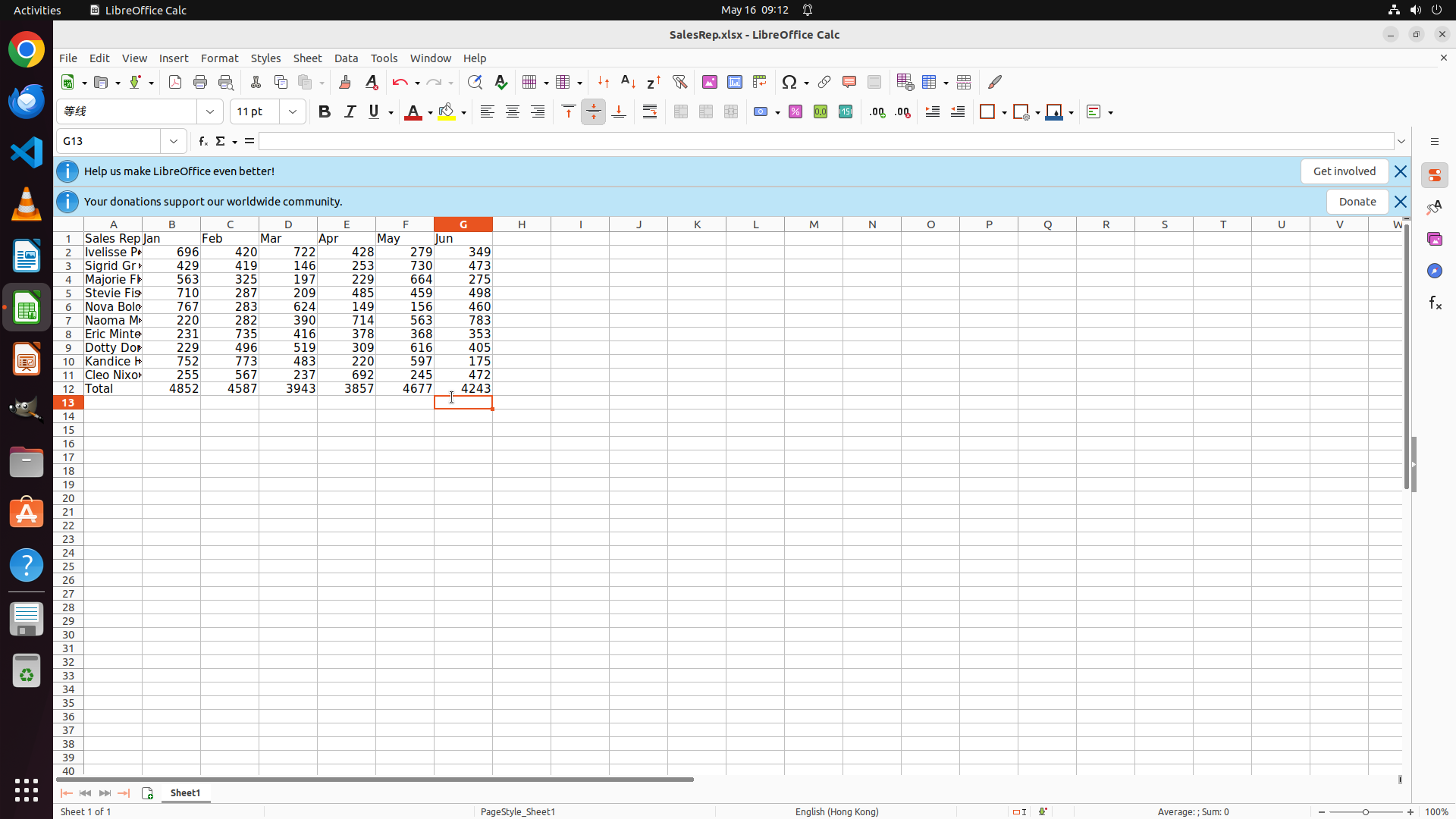}
\casestep{Steps~21--23: hand off to a selection AU}
{At the phase boundary the planner temporarily selects no AU and freely selects \texttt{B1:G1}. Fresh retrieval then adopts AU~\texttt{00557}, which binds \texttt{anchor\_total\_cell=B12} and \texttt{end\_total\_cell=G12}.}
{Extend the header selection to the Total row, constructing the non-contiguous month-label and total-value ranges required by the chart.}
{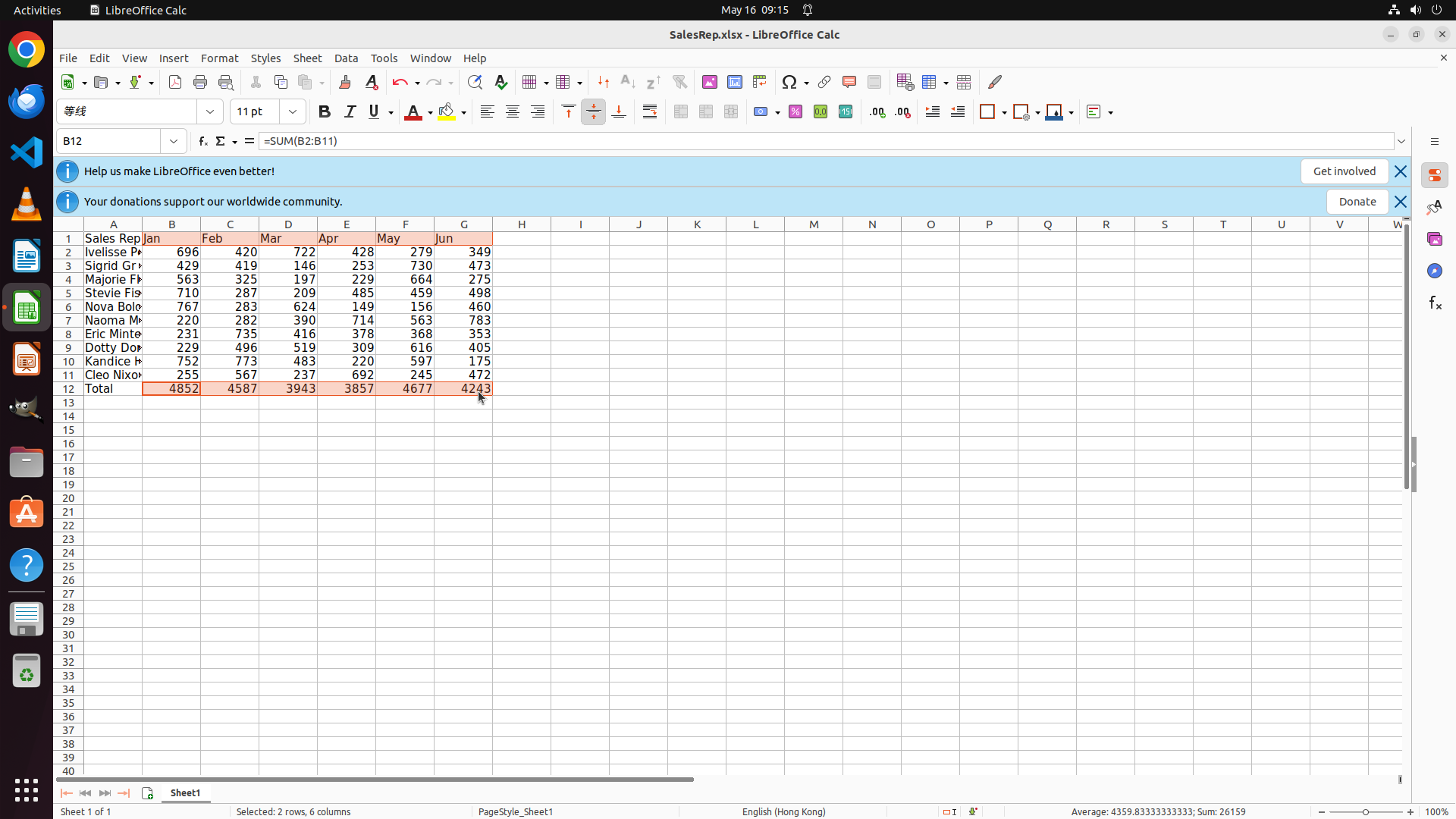}
\casestep{Steps~24--26: retrieve chart-entry guidance}
{The planner again leaves AU mode at the completed selection boundary. Fresh retrieval selects AU~\texttt{00416}, with \texttt{target\_menu=Insert} and \texttt{chart\_command=Chart...}.}
{Open the Insert menu and invoke Chart to launch the Chart Wizard while preserving the selected source data.}
{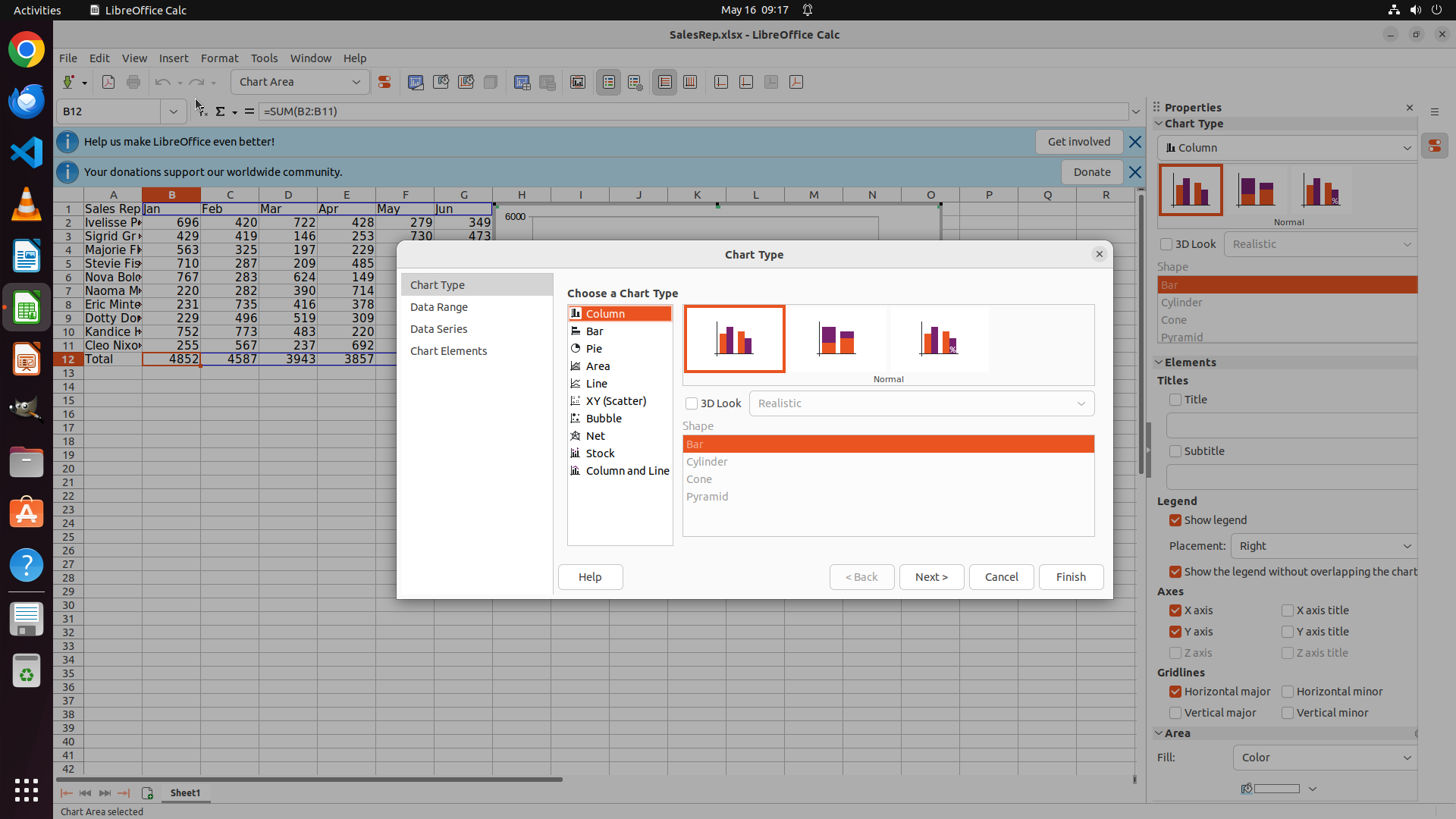}
\casestep{Steps~27--30: combine free choice and chart AU}
{With no active AU at step~27, the base agent chooses the Line chart type. Retrieval at step~28 then selects AU~\texttt{00459}, binding category labels to Jan--Jun, the series to Total, and the source to \texttt{B1:G1} plus \texttt{B12:G12}.}
{Verify the source ranges, finish the Chart Wizard, and reposition the chart below the table. The AU advises the remaining chart workflow without overriding the agent's earlier chart-type choice.}
{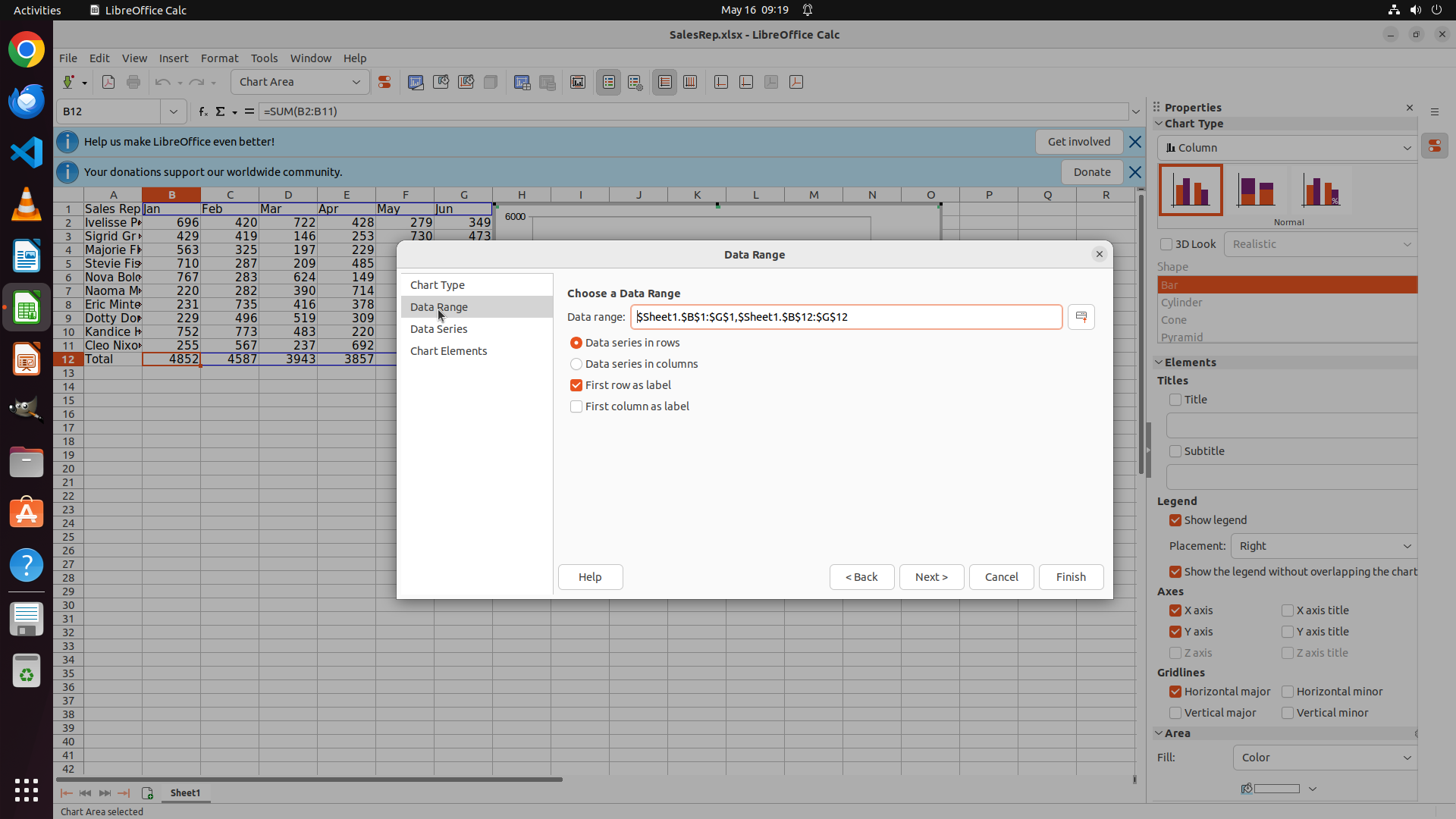}
\casesteplast{Step~31: finish chart placement}
{Control status: \texttt{task\_completed}; totals computed, chart inserted and repositioned; task score: 1.0.}
{Verify that the visible worksheet satisfies both task requirements and terminate without another UI action.}
{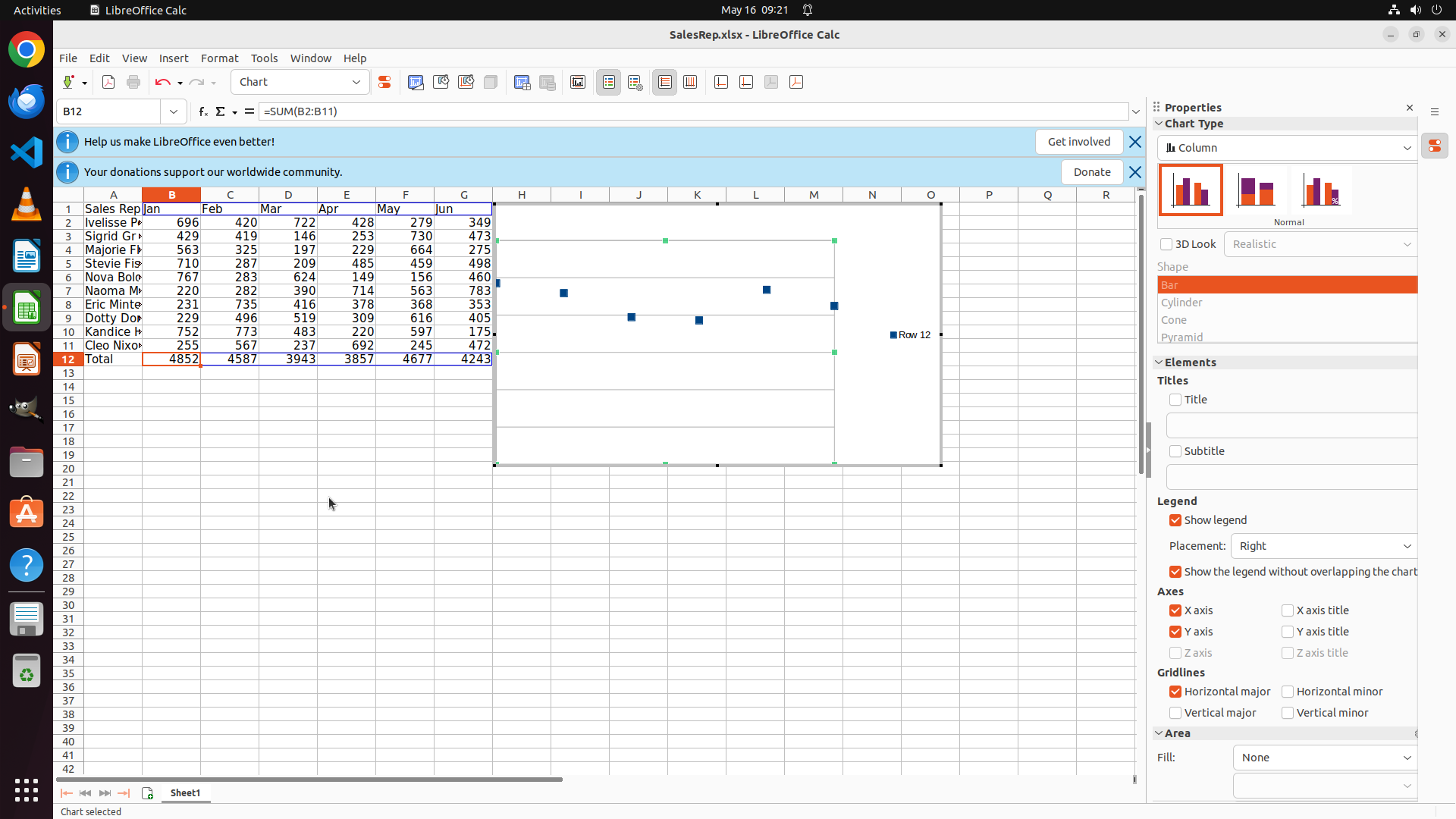}
\end{casetrajectory}

\FloatBarrier
\paragraph{Analysis.}
Case~A shows why WANDER treats AUs as advice rather than policy constraints. The controller does not equate any deviation with AU failure: at step~6, the expected after-state reveals that the formula succeeded but cursor grounding deviated, so \texttt{au\_blocked} produces a one-click repair and the same path resumes. Nor does the agent carry an AU beyond its useful scope. At the boundaries between total calculation, range selection, chart insertion, and chart configuration, it temporarily returns to free planning and adopts a new AU only when the screen satisfies that AU's preconditions. This trajectory directly exhibits monitoring, continuation, local recovery, no-AU operation, and task completion. It contains no explicit rejection of an already retrieved candidate.

\FloatBarrier
\subsection{Case~B: Recombining Independent Traces for Cross-Application Search}
\label{sec:appendix-case-b}

\paragraph{Task.}
Instruction: ``Could you help me copy the data in Cell~B6 in this Libreoffice Calc file and search it in the Chrome browser.'' The spreadsheet \texttt{cell\_search.xls} contains the value ``Nereida'' in cell~B6. The evaluation checks whether the browser navigates to a Google search for ``Nereida.''

\paragraph{Outcome.}
WANDER completes the task in 7 steps with a score of~1.0 by composing copy and search AUs constructed from three independent source traces. None of these traces contains the target end-to-end workflow; their parameters are rebound to cell~\texttt{B6} and query ``Nereida'' at runtime.

\paragraph{Source-trace provenance.}
This case was selected because the adopted AU paths can be traced to three independent recording sessions, none of which demonstrates the target copy-and-search workflow end to end. Table~\ref{tab:case-b-provenance} follows each runtime AU back to the exact Phase-2 unit instances from which its path was constructed. The source traces have different original goals: spreadsheet duplicate cleanup, city-population research, and monthly-budget research. WANDER retains only the locally reusable fragments and binds them to the target task at runtime.

\begin{center}
\begin{minipage}{\textwidth}
\centering
\footnotesize
\setlength{\tabcolsep}{4pt}
\renewcommand{\arraystretch}{0.96}
\begin{tabularx}{\textwidth}{@{}p{0.15\textwidth}p{0.37\textwidth}X@{}}
\toprule
Runtime AU & Source trace and original workflow & Extracted fragment $\rightarrow$ runtime reuse \\
\midrule
AU~\texttt{00412}, \texttt{path\_002}
& \texttt{user\_2/trace\_08}, \texttt{seg\_002}, source steps~1--2. Its relevant workflow is: open a duplicate-name workbook $\rightarrow$ repeatedly copy entries from \emph{Duplicates} to \emph{Names} $\rightarrow$ save the cleaned sheet. The recording then continues with unrelated spreadsheet tasks; only this local fragment enters the AU.
& Select a populated source cell $\rightarrow$ press Ctrl+C. At runtime, the parameters are rebound to \texttt{target\_cell=B6}, \texttt{cell\_content=Nereida}, and \texttt{source\_column=First Name}. Because B6 is already selected, the agent enters the AU at its remaining Ctrl+C action. \\
\addlinespace
AU~\texttt{01504}, \texttt{path\_001}
& \texttt{user\_1/trace\_297}, \texttt{seg\_001}, source steps~1--3: search for populated cities $\rightarrow$ inspect a source $\rightarrow$ build and save a Calc table $\rightarrow$ summarize it in Impress. The same path includes \texttt{user\_1/trace\_312}, source steps~11--13: open Calculator $\rightarrow$ inspect a budget folder and spreadsheet $\rightarrow$ search for budgeting guidance in Chrome.
& Focus a browser search field $\rightarrow$ type a parameterized query $\rightarrow$ press Enter. At runtime, \texttt{search\_field} is bound to the Chrome address bar and \texttt{search\_query} to ``Nereida.'' \\
\bottomrule
\end{tabularx}
\captionof{table}{Provenance of the AU paths recomposed in Case~B. The source step ranges refer to the Phase-2 unit instances stored in the AU-construction checkpoints.}
\label{tab:case-b-provenance}
\end{minipage}
\end{center}

\begin{casetrajectory}{Case study for cross-application copy-and-search. (ID: f8cfa149-d1c1-4215-8dac-4a0932bad3c2)}{tab:case-b-trajectory}
\casestep{Step~1: navigate to target cell}
{Mode: free planning; initial active cell: K46; target cell: B6.}
{Type ``B6'' into the Name Box and press Enter, bringing the target cell and its value ``Nereida'' into focus.}
{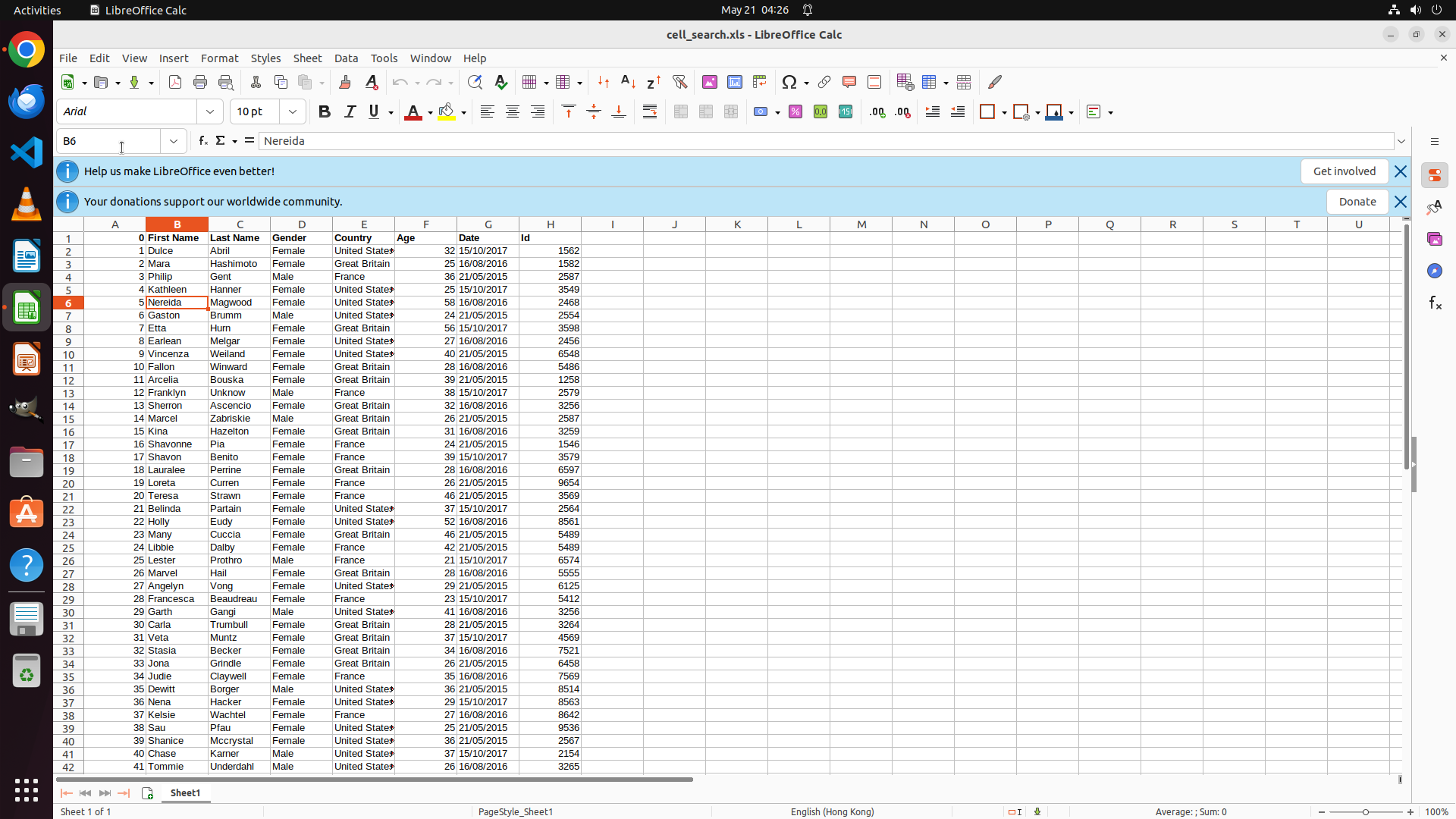}
\casestep{Step~2: copy with source-cell AU}
{State--intent retrieval selects AU~\texttt{00412}, \texttt{path\_002}, extracted from \texttt{trace\_08/seg\_002/steps~1--2}; parameters include \texttt{target\_cell=B6} and \texttt{cell\_content=Nereida}.}
{The source path begins with selecting a cell, but that precondition is already satisfied by Step~1. Join the path at Ctrl+C, place ``Nereida'' on the clipboard, and let reflection mark the AU as \texttt{au\_completed}.}
{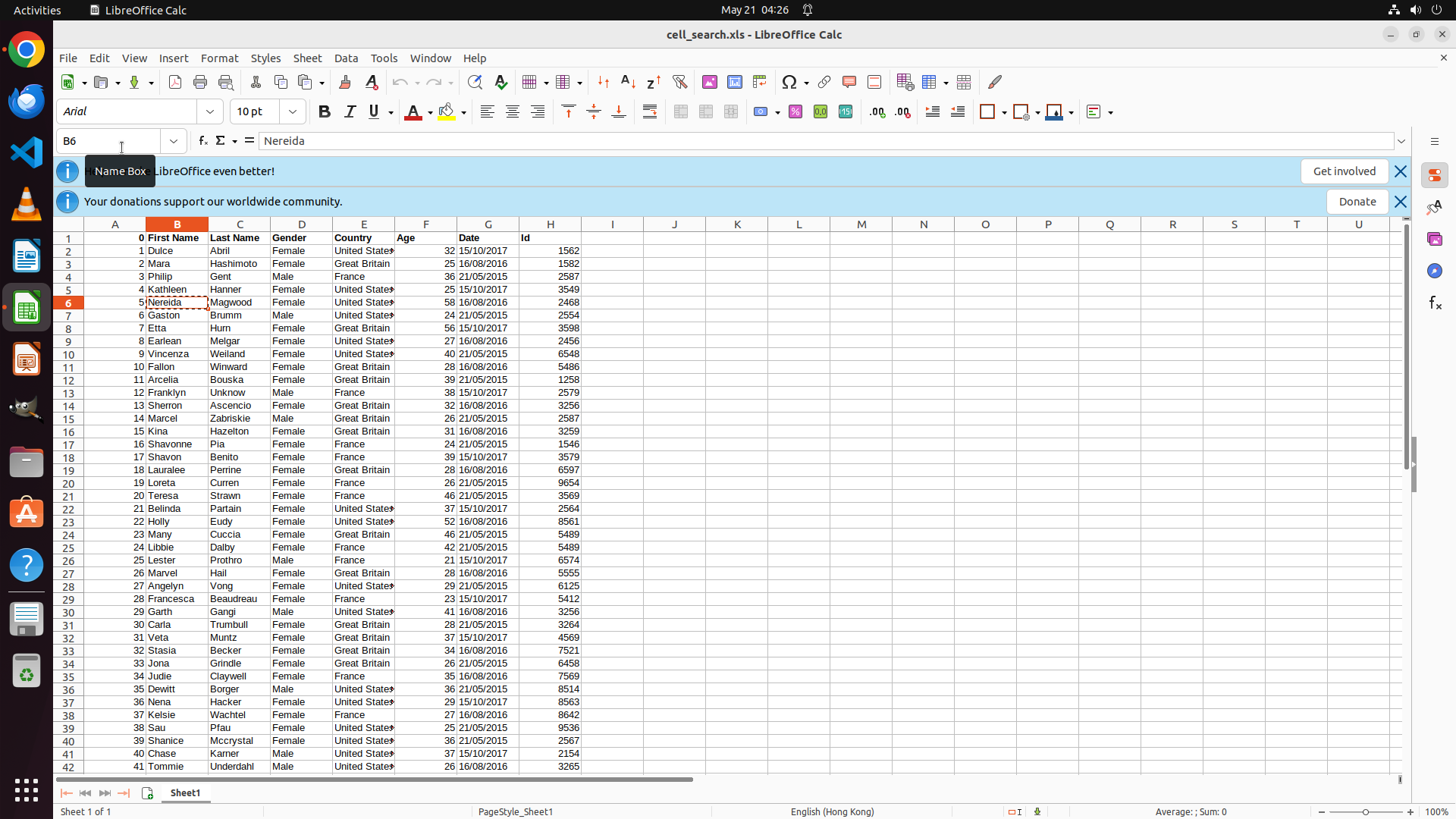}
\casestep{Step~3: re-retrieve and encounter a blocked switch}
{After AU~\texttt{00412} completes, fresh State--intent retrieval selects AU~\texttt{01504}, \texttt{path\_001}, aggregated from search fragments in \texttt{trace\_297} and \texttt{trace\_312}; \texttt{search\_query=Nereida}.}
{Click the dock icon to switch toward Chrome, but the foreground becomes LibreOffice Writer instead, exposing a grounding failure.}
{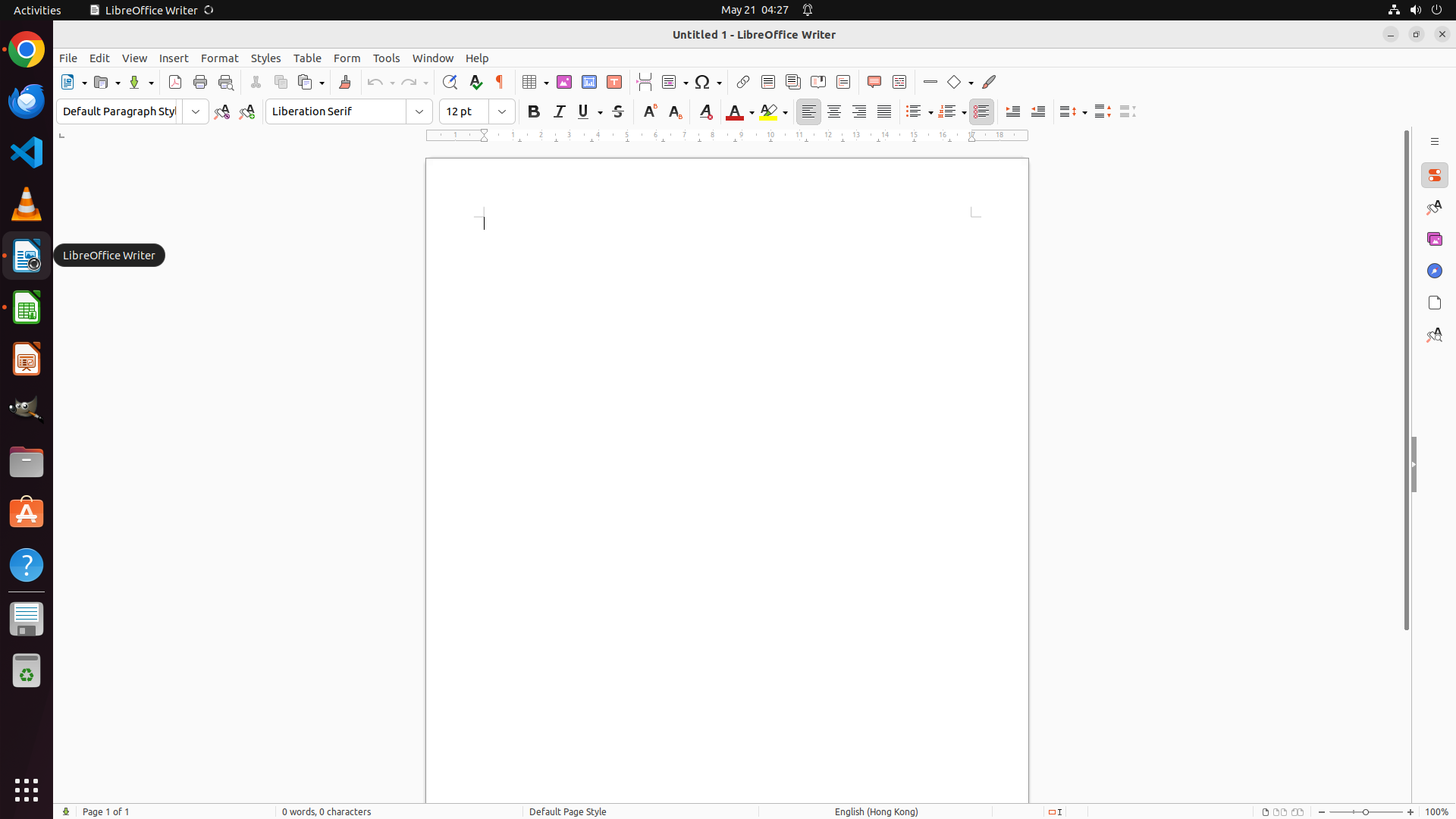}
\casestep{Step~4: recover to Chrome}
{Active AU remains \texttt{01504}; recovery target: Chrome address bar.}
{Retry the application switch with a more precise Chrome target; Chrome comes to the foreground and the address bar is selected.}
{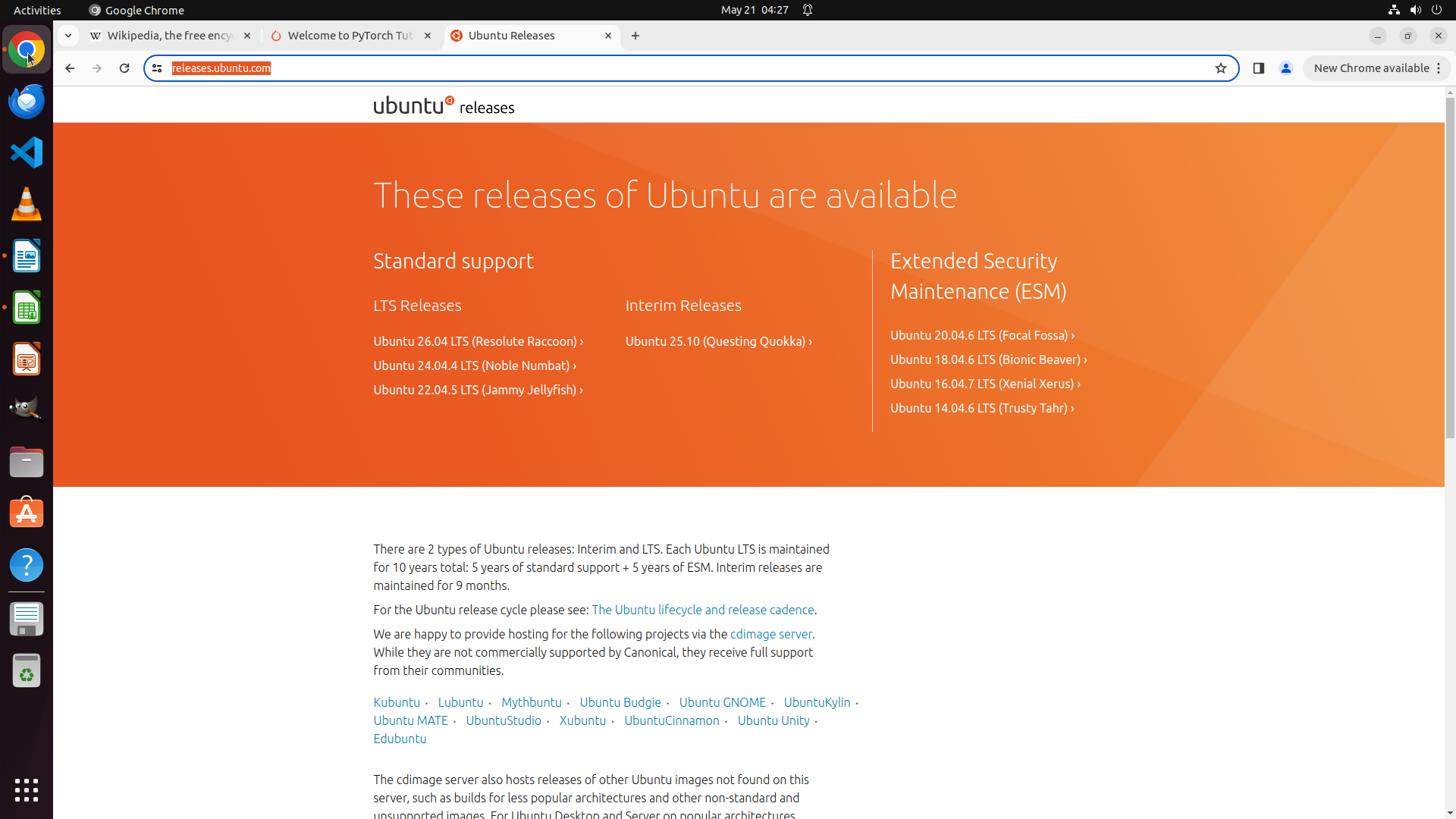}
\casestep{Step~5: enter query}
{Active AU: \texttt{01504}; query parameter: \texttt{Nereida}.}
{Type ``Nereida'' into the selected Chrome address bar, overwriting the previous URL while staying within the search workflow.}
{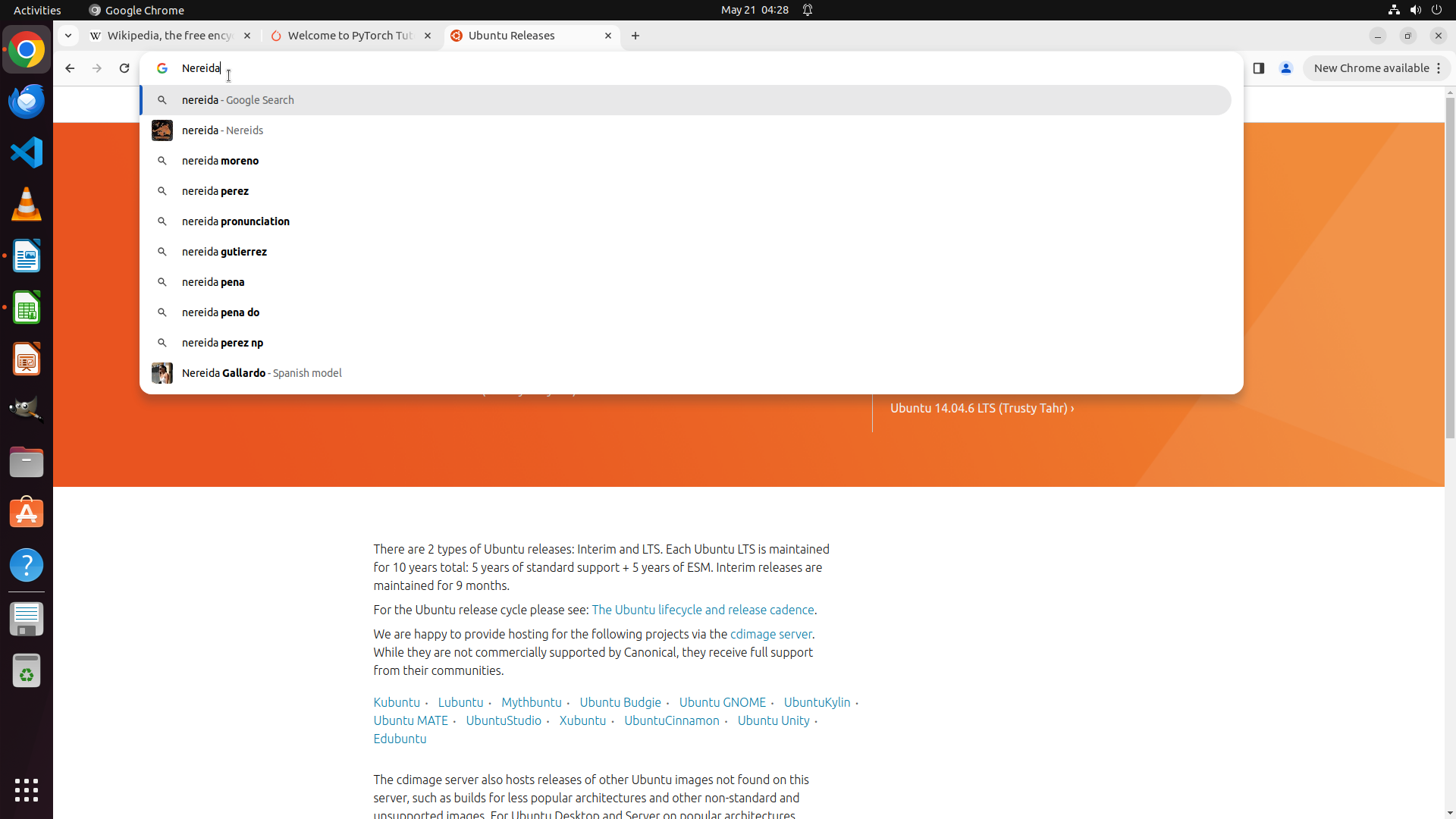}
\casestep{Step~6: execute search}
{Active AU: \texttt{01504}; remaining path step: submit the query.}
{Press Enter to execute the search, causing Chrome to navigate to Google results for ``Nereida.''}
{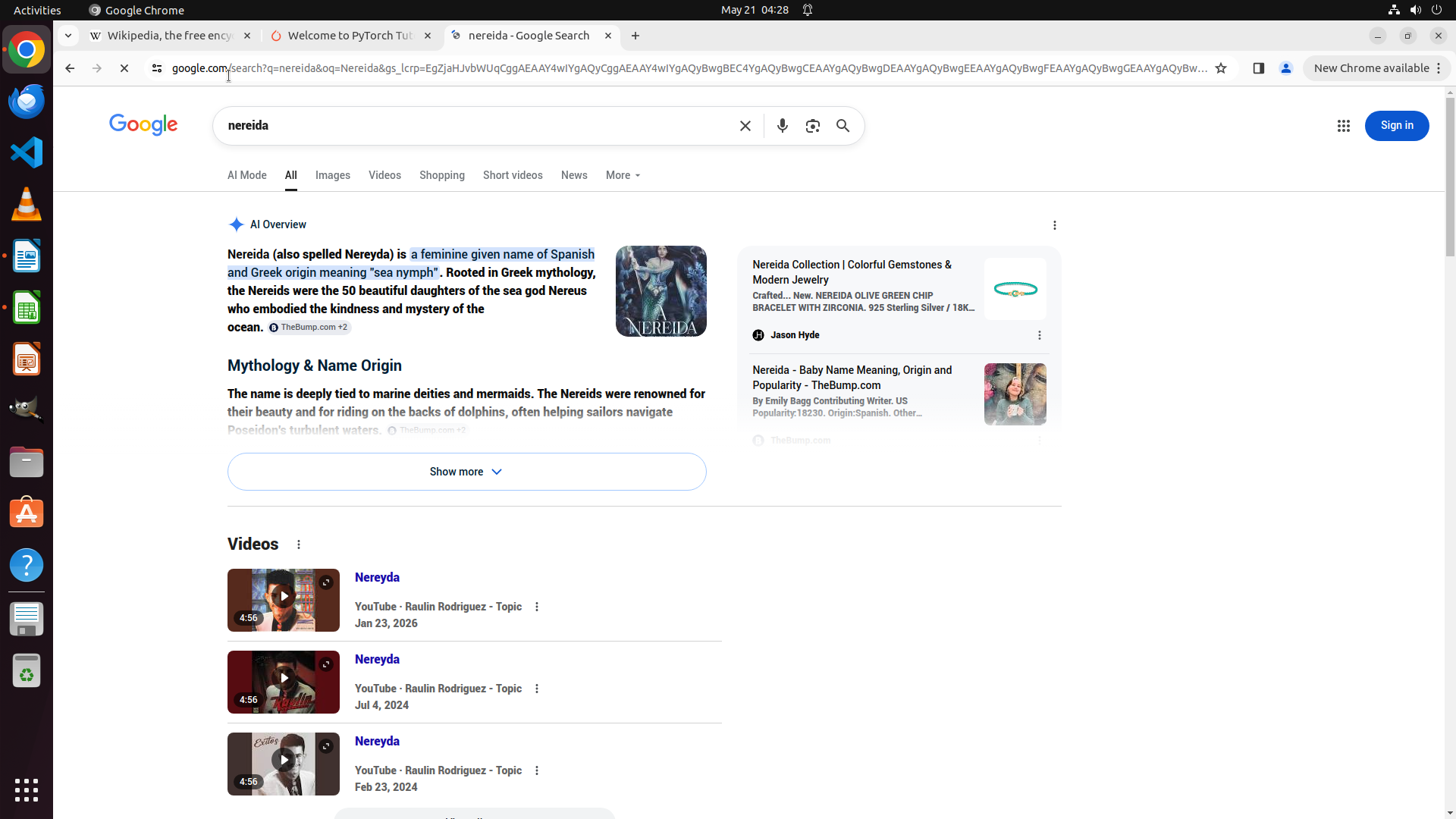}
\casesteplast{Step~7: verify completion}
{Final state: Google results page loaded; task score: 1.0.}
{Observe that Chrome displays the search results for ``Nereida'' and terminate the task.}
{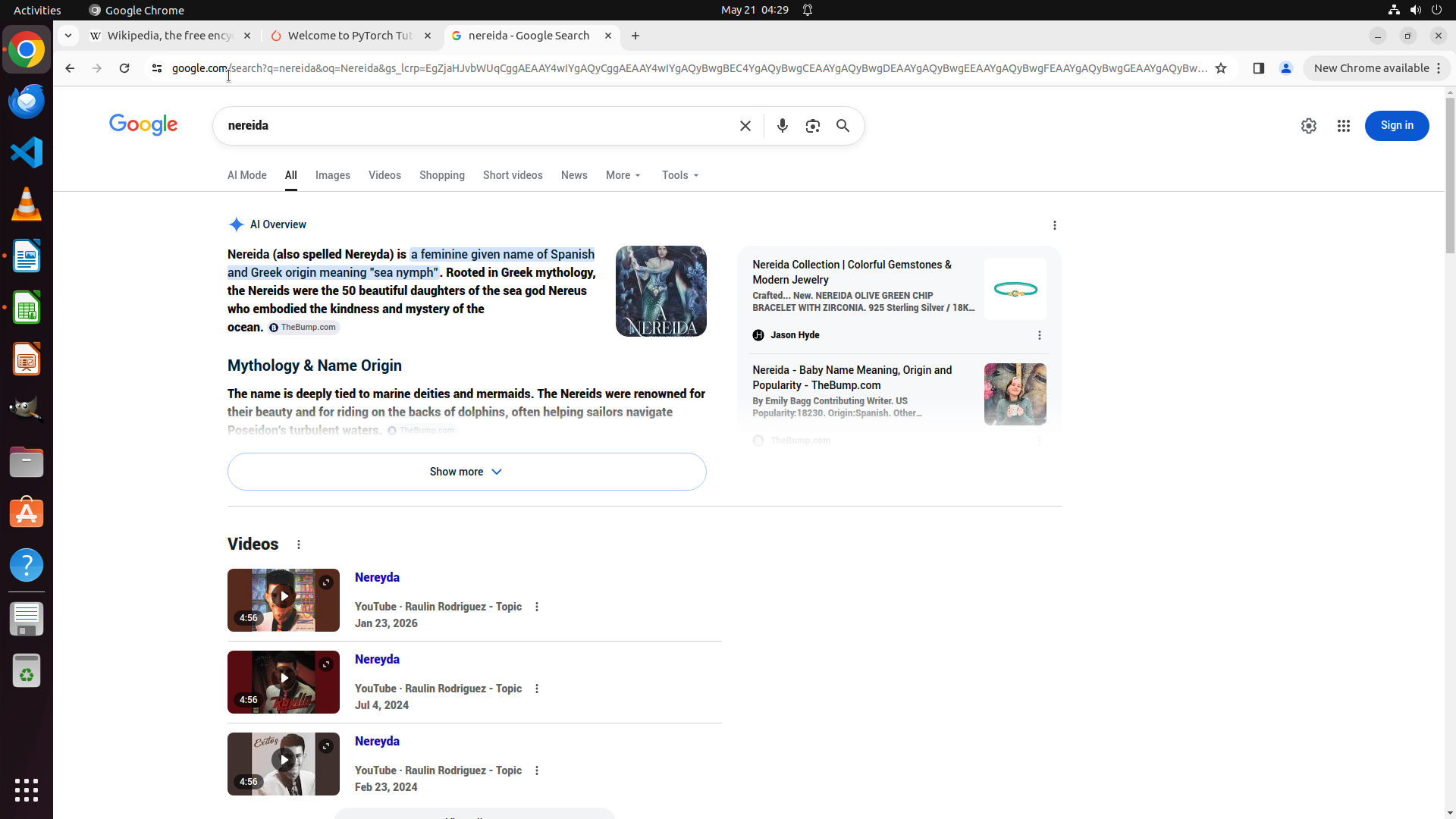}
\end{casetrajectory}

\FloatBarrier
\paragraph{Analysis.}
This case exposes the full decomposition--recomposition chain rather than merely showing that retrieval occurred. In the first source trace, copying a cell served spreadsheet cleanup; in the other two, browser search served research and budgeting. Phase~2 cuts out only the local select-and-copy and search fragments, and AU construction replaces the source-specific cells, values, fields, and queries with parameters. At runtime, the agent composes these fragments in an order absent from every source trace: navigate to B6 $\rightarrow$ copy ``Nereida'' $\rightarrow$ switch applications $\rightarrow$ search for ``Nereida.'' State awareness also prevents rigid replay. The first action of AU~\texttt{00412} is skipped because B6 is already selected, while AU~\texttt{01504} remains active through a failed window switch and resumes once Chrome is foregrounded. Thus, the successful score of~1.0 is not evidence of retrieving a matched full demonstration; it is evidence that independently collected procedural fragments can be rebound and composed to solve a new cross-application task.

\subsection{Case~C: Comparative Success and Full-System Failure}
\label{sec:appendix-case-c}

\begin{center}
\begin{minipage}{\columnwidth}
\footnotesize
\begin{tabularx}{\columnwidth}{@{}p{0.22\columnwidth}X@{}}
\toprule
\multicolumn{2}{@{}l}{\textbf{Comparative success}} \\
Task & Raise the GNOME system output volume to its maximum level. \\
Agent-S3 & $0.0$, 3 steps \\
WANDER & $1.0$, 3 steps \\
Observation & AU~\texttt{02182} anchors the action to the output-volume slider and binds its endpoint to the far-right maximum position. \\
\midrule
\multicolumn{2}{@{}l}{\textbf{Full-system failure}} \\
Task & In GIMP, fill only the Background layer with green while preserving the upper object layer. \\
Agent-S3 & $1.0$, 9 steps \\
WANDER & $0.0$, 13 steps \\
Observation & The selected fill AU assumes a green foreground; the run opens the wrong color control and terminates without the evaluator-required export. \\
\bottomrule
\end{tabularx}
\captionof{table}{Matched GPT-5.5 cases illustrating a WANDER-specific benefit and a complete-system failure. Recorded steps include final termination.}
\label{tab:case-c-comparison}
\end{minipage}
\end{center}

\paragraph{Run provenance.}
The comparative-success task ID is \texttt{28cc3b7e-b194-4bc9-8353-d04c0f4d56d2}; the full-system-failure task ID is \texttt{734d6579-c07d-47a8-9ae2-13339795476b}. These identifiers link the case descriptions to the released instructions, evaluator records, and trajectories.

\paragraph{Why the comparative case succeeds.}
Both runs begin by clicking the top-right status area. Agent-S3 then issues a zero-distance drag from $(1895,13)$ back to $(1895,13)$ on the top bar, which closes the panel without moving the volume control; it nevertheless terminates on the next step and receives~0.0. WANDER observes the open panel and selects AU~\texttt{02182}, path~\texttt{001}. The stored path specifies status-area activation followed by a drag on the output-volume slider. Its source instance lowered the volume, while runtime binding changes \texttt{target\_volume\_level} to maximum and \texttt{target\_volume\_position} to the far-right endpoint. Because the panel is already open, WANDER executes the remaining drag from the visible knob at $(1810,57)$ to $(1890,57)$ and confirms that the slider reaches the right edge before terminating. The evaluator returns~1.0. The AU therefore supplies the correct control, action geometry, and parameterized endpoint for the only task condition.

\paragraph{Why the failure occurs.}
The GIMP AU is locally relevant and was learned from a source unit that filled a background region while preserving an upper layer. Its stored path assumes that the foreground color is already green. In the evaluated state the foreground color is black, so the agent first tries to repair the precondition. Visual grounding confuses the overlapping foreground and background swatches and opens the wrong modal control. Advisory control detects the deviation and eventually abandons the path, but only after spending actions on dialog recovery; a later completion prediction also fails to verify the evaluator-required exported artifact. Agent-S3 succeeds by switching early to a direct layer-editing route. This failure shows two limits of naturalistic reuse: a rare source fragment may encode an overly narrow UI precondition, and delayed rejection can still alter the trajectory enough to reduce performance. Stronger precondition validation and artifact-aware completion checks are direct avenues for improvement.

\section{Action Unit Examples}
\label{sec:appendix-au-examples}
The two examples below are drawn from frozen OSWorld construction artifacts and selected to expose complementary Unit-Tree structures. AU~\texttt{01134} comes from the task-agnostic OSWorld base; AU~\texttt{00438} comes from a task-agnostic base and provides a compact example in which every stored path reaches the same operational effect. These examples illustrate construction behavior and do not represent the frequency distribution of the full AU inventory characterized in Section~3.4 of the main paper.

\subsection{AU~\texttt{01134}: Custom Text-Color Editing in LibreOffice Impress}

This AU exposes the internal structure retained by a high-support Unit Tree. It aggregates 19~unit instances from two participants into 11~stored paths with 7~root-level entry branches. Ten instances end with a font color applied; nine end with the custom color picker open, preserving a useful intermediate state for inspecting or entering an exact color.

\textbf{Intent and observed states.}
The stored intent is ``Apply a specified custom text color to \texttt{\{target\_element\}} through the font color custom color picker.'' Source instances begin from several compatible states: the target text may already be active, may require a click, or may require Ctrl+A, a double-click, or a triple-click to select it. Terminal effects are path-specific. Application paths close the picker and recolor the target text; preparation paths leave the Pick a Color dialog open with its RGB and Hex fields available.

\textbf{Observed parameter roles.}
The construction record retains path-local field names; the following table groups synonymous fields by their operational role.
\begin{center}
\centering
\small
\begin{tabularx}{\textwidth}{@{}p{0.20\textwidth}p{0.35\textwidth}X@{}}
\toprule
Role & Source fields & Observed values (examples) \\
\midrule
Formatting target & \texttt{target\_element}, \texttt{target\_text\_object}, \texttt{target\_text} & slide titles; master-layout slide-number placeholders; roadmap headings \\
Font-color control & \texttt{font\_color\_dropdown}, \texttt{color\_control} & Font Color control in the Character section of the Properties sidebar \\
Custom-color UI & \texttt{custom\_color\_option}, \texttt{custom\_color\_dialog}, \texttt{hex\_input\_field} & ``Custom Color\ldots''; Pick a Color dialog; Hex \# field \\
Color value & \texttt{color\_value}, \texttt{color\_hex\_value}, \texttt{new\_color\_value} & \texttt{0b4577}; \texttt{800000}; \texttt{\#5F77BB}; \texttt{ff0000}; \texttt{000000} \\
Confirmation & \texttt{confirm\_button} or keyboard input & OK button; Enter \\
\bottomrule
\end{tabularx}
\end{center}

\textbf{Representative path groups.}
\begin{itemize}\setlength\itemsep{0pt}
\item \emph{Typed-value application} (Paths~003--004; 7 instances): open Font Color $\to$ open Custom Color $\to$ select the Hex field $\to$ type the bound value $\to$ confirm with OK or Enter.
\item \emph{Pasted-value application} (Paths~001--002; 2 instances): follow the same picker route, paste the bound hex value, and confirm it.
\item \emph{Palette application} (Path~008; 1 instance): activate the text object, open Font Color, and apply an observed palette swatch directly.
\item \emph{Picker preparation} (Paths~005--007 and 009--011; 9 instances): select the target by clicking, Ctrl+A, double-clicking, or triple-clicking, then open Custom Color and terminate with the exact-color controls visible.
\end{itemize}
Shared prefixes consolidate repeated interaction, while the entry branches preserve distinct selection states and the suffixes preserve typed, pasted, and palette-based color choices. The terminal action descriptions distinguish picker-open and color-applied outcomes, allowing state-aware control to validate the GUI state reached by the selected path.

\subsection{AU~\texttt{00438}: Enable AutoFilter in LibreOffice Calc}

This AU aggregates three unit instances from three independent source traces into three stored paths and three root-level entry branches. The instances operate on different workbooks and table ranges, yet every path ends with AutoFilter controls visible in the table's header row and leaves the cell contents unchanged.

\textbf{Intent and observed states.}
The stored intent is ``Enable AutoFilter controls for \texttt{\{selected\_range\}} so the spreadsheet dataset can be filtered by its header columns.'' The source states differ in how much preparation has already been completed: one begins outside the table, one begins with the top-left header cell active, and one begins with the full range selected. The common after-state has the Data menu and any confirmation dialog closed, filter drop-down buttons visible in the relevant header cells, and the spreadsheet contents unchanged.

\textbf{Observed parameter roles.}
\begin{center}
\centering
\small
\begin{tabularx}{\textwidth}{@{}p{0.20\textwidth}p{0.34\textwidth}X@{}}
\toprule
Role & Source fields & Observed values (examples) \\
\midrule
Workbook context & \texttt{target\_workbook}, \texttt{target\_sheet} & \texttt{movies.xlsx}/\texttt{seen\_movies}; \texttt{tuition\_payment.xlsx} \\
Table range & \texttt{selected\_range}, \texttt{target\_table\_range} & \texttt{A1:K32}; \texttt{A1:C27} \\
Range endpoints & \texttt{top\_left\_header\_cell}, \texttt{bottom\_right\_table\_cell} & header cell \texttt{A1}; bottom-right data cell \texttt{C27} \\
Filter command & \texttt{data\_menu}, \texttt{autofilter\_command} & Data menu; AutoFilter command \\
Header confirmation & \texttt{header\_row}, \texttt{confirm\_button} & first row; Yes button \\
\bottomrule
\end{tabularx}
\end{center}

\textbf{Stored paths.}
\begin{itemize}\setlength\itemsep{0pt}
\item \textsc{Path 001}: select the top-left header cell $\to$ Shift-click the bottom-right table cell $\to$ open Data $\to$ activate AutoFilter.
\item \textsc{Path 002}: open Data $\to$ activate AutoFilter $\to$ confirm that the first row contains column headers.
\item \textsc{Path 003}: with \texttt{selected\_range} already active, open Data $\to$ activate AutoFilter.
\end{itemize}
The branches encode three compatible entry states and converge on the same visible effect. This example shows how a Unit Tree retains optional range selection and header confirmation while preserving a single operational intent across every terminal path.

\section{AU Construction Details}
\label{sec:appendix-construction}

\subsection{Participants, Collection Protocols, and Corpus Statistics}
\label{sec:appendix-participants}

We define a \emph{session} as one continuous interaction record bounded by starting and stopping the recorder. OSWorld derives realistic tasks from tutorials, how-to websites, Q\&A forums, and scenarios inspired by daily life~\cite{xie2024osworld}. Before collection, we similarly surveyed these external sources to organize common desktop work into broad activity types and identify the app families commonly used for them. We then aligned the recording OS and installed-app environment with OSWorld and verified coverage of its evaluated app families, while allowing participants to use additional apps required by their recurring work. Here, task-agnostic means that participants never saw evaluation instances or task-specific artifacts; app and domain families were used only to align the environment and recruitment scope. Table~\ref{tab:appendix-collection-statistics} reports the collection protocols and complete frozen-corpus inventories.

\begin{table*}[t]
\centering
\scriptsize
\setlength{\tabcolsep}{3.2pt}
\begin{tabularx}{\textwidth}{@{}>{\raggedright\arraybackslash}p{0.18\textwidth}>{\raggedright\arraybackslash}p{0.13\textwidth}>{\raggedright\arraybackslash}p{0.20\textwidth}>{\centering\arraybackslash}p{0.09\textwidth}X@{}}
\toprule
AU base & Participants & Calendar span & Device profiles & Task access during collection \\
\midrule
OSWorld task-agnostic
& 5
& Mar.~14--May~27; 20 active days
& 3
& No evaluation task, variant, initial state, reference trajectory, or evaluator
\\
SCUBA task-agnostic
& 3 with enterprise-CRM experience
& May~3--20; 16 active days
& 3
& No query, template, variant, paired article, initial state, demonstration, or evaluator
\\
\bottomrule
\end{tabularx}

\vspace{0.45em}
\begin{tabular}{@{}lrrrrrrrr@{}}
\toprule
AU base & Sessions & Segments & Events & Units & AUs & Mean min.\textsuperscript{$\dagger$} & Events/session & Units/session \\
\midrule
OSWorld task-agnostic & 743 & 1,669 & 14,699 & 6,237 & 2,555 & 14.9 & 19.8 & 8.4 \\
SCUBA task-agnostic & 265 & 1,179 & 5,696 & 3,010 & 1,087 & 16.2 & 21.5 & 11.4 \\
\bottomrule
\end{tabular}
\caption{Participants, collection conditions, and frozen-corpus statistics for the two task-agnostic AU bases. All dates are in 2026. A device profile is a distinct OS--display-resolution configuration. Events are unique retained source-step references entering at least one unit; units are concrete Phase-2 instances entering abstraction, parameterization, and intent clustering. \textsuperscript{$\dagger$}Approximate recorder-open minutes per retained session, derived from the collection logs; the frozen phase-3 snapshots do not preserve exact recorder start and stop timestamps. All other counts are exact.}
\label{tab:appendix-collection-statistics}
\end{table*}

\FloatBarrier

The collection logs give an estimated recorder-open exposure of 184.5 hours for the OSWorld corpus and 71.6 hours for SCUBA. The retained metadata identifies three OS--resolution profiles in each corpus. Physical-device identifiers were not stored, so we do not report a physical-device count.

\paragraph{Task-agnostic OSWorld collection.}
To cover a broad range of application domains and interaction patterns, we recruited five participants whose regular computer workflows emphasize different tool ecosystems:
\begin{itemize}
\item \textbf{Software developer}: integrated development environments (IDEs), terminals, and browser-based tools.
\item \textbf{Marketing specialist}: email clients, office presentation tools (e.g., Microsoft PowerPoint and LibreOffice Impress), and e-commerce platforms.
\item \textbf{Academic researcher}: reference managers, doc editors, and data-analysis notebooks.
\item \textbf{Administrative assistant}: office productivity suites (e.g., Microsoft Excel/Word and LibreOffice Calc/Writer), form filling, and calendar scheduling.
\item \textbf{Graphic designer}: design suites, asset management, and color/format dialogs.
\end{itemize}

The recording environment covered OSWorld's evaluated app families and also included additional apps used in participants' workflows. The broad activity types guided recruitment and aggregate corpus auditing; they were never presented as session-level assignments. The collector brief stated: ``During recording, continue the computer work you would ordinarily choose to do. Use your own goals, files, and applications. Work in your usual manner, including exploration, corrections, and application switching, and stop when you consider the work complete.''

\paragraph{Task-agnostic SCUBA collection.}
We recruited three participants with prior experience in CRM administration, sales operations, or customer service and recorded role-conditioned work in a Salesforce developer sandbox. SCUBA's administrator, sales, and service personas and its high-level capability taxonomy were used for recruitment and corpus organization. After generic Salesforce onboarding unrelated to any benchmark task, participants reproduced recurring activities from their professional experience using synthetic records and self-chosen values. The collector brief stated: ``Work in the synthetic CRM using a recurring activity from your professional role. Choose the concrete objective, records, values, procedure, and completion criterion yourself; exploration, corrections, and alternative paths are allowed.''

\paragraph{Example of naturalistic AU reuse.}
Case~B combines local AUs extracted from three longer, participant-chosen sessions with different objectives. Table~\ref{tab:naturalistic-trace-evidence} shows the original activity and the small interaction fragment later reused in Case~B.

\FloatBarrier

\begin{table*}[!ht]
\centering
\small
\begin{tabularx}{\textwidth}{@{}p{0.16\textwidth}p{0.52\textwidth}X@{}}
\toprule
Source session & Participant-chosen activity & Fragment reused in Case~B \\
\midrule
\shortstack[l]{\texttt{user\_2/}\\\texttt{trace\_08}}
& Clean duplicate names and continue routine spreadsheet work across multiple workbooks.
& Select and copy one populated Calc cell. \\
\addlinespace
\shortstack[l]{\texttt{user\_1/}\\\texttt{trace\_297}}
& Research the three most populated cities, record them in Calc, and summarize them in Impress.
& Enter and submit a browser search. \\
\addlinespace
\shortstack[l]{\texttt{user\_1/}\\\texttt{trace\_312}}
& Assemble a monthly-budget workspace using Calculator, files, Calc, and Chrome.
& Launch Chrome and perform a parameterized search. \\
\bottomrule
\end{tabularx}
\caption{Three participant-chosen source sessions and the local interaction fragments later reused in Case~B. The examples illustrate how short AUs can be extracted from longer task-agnostic sessions and recombined at runtime.}
\label{tab:naturalistic-trace-evidence}
\end{table*}

\FloatBarrier

\subsection{Event Schema}

Each raw event in a naturalistic trace records low-level metadata---screen coordinates, key codes, and window handles---that must be converted into semantically meaningful descriptions before unit extraction. Table~\ref{tab:event-schema} summarizes the fields produced by the grounding step.

\begin{table*}[!ht]
\centering
\small
\begin{tabular}{lll}
\toprule
Field & Type & Description \\
\midrule
\texttt{action\_desc} & str & NL description of the interaction \\
\texttt{state\_before} & str & NL summary of the screen before the action \\
\texttt{state\_after} & str & NL summary of the screen after the action \\
\texttt{preconditions} & list[str] & Conditions for the action to be meaningful \\
\texttt{effects} & list[str] & Verifiable outcomes of the action \\
\bottomrule
\end{tabular}
\caption{Fields produced by the grounding and annotation step for each event.}
\label{tab:event-schema}
\end{table*}

\FloatBarrier

\paragraph{Action grounding.}
For mouse events, the grounding model identifies the UI element at the click position using the before-state screenshot---e.g., translating a click at coordinates $(532, 418)$ into ``click the \emph{Ship to} input field.'' For keyboard events, the model reports the typed content together with the target field inferred from the cursor position. The after-state screenshot is used to verify the grounding: if the observed change is inconsistent with the predicted target, the event is flagged for re-annotation.

\paragraph{State description.}
Each event receives a before-state and after-state description covering the active application, visible UI elements, and their current values. These descriptions serve dual purposes: they provide context for the LLM annotation stage, and they become the concrete before/after states of unit instances after segmentation.

\paragraph{Merging compound events.}
Consecutive scroll events are merged into a single compound event retaining only the first before-state and the last after-state; intermediate scroll positions are discarded. Consecutive typing events within the same text field are similarly merged into a single event with the final text content. These merges reduce event-stream length without losing semantic content.

\subsection{Denoising Rule Set}
\label{sec:appendix-denoising}

Naturalistic traces contain several categories of noise arising from the uncontrolled recording setting. We group them by interference level and apply the rules listed in Table~\ref{tab:denoising-rules}. R1 and R2 are described in the main text; the remaining rules are applied after them. The rules are intentionally conservative: they remove only events whose observable patterns indicate ineffectiveness, immediate reversal, or transient interruption, while preserving genuine exploratory behavior such as multiple search queries or tab-switching for comparison.

\begin{table*}[!ht]
\centering
\small
\begin{tabular}{clp{9.5cm}}
\toprule
ID & Category & Description \\
\midrule
\multicolumn{3}{l}{\textit{Level-I interference}} \\
R1 & Ineffective clicks & Click with no visual change (CLIP similarity $> 0.98$). The click and its surrounding inactivity are removed. \\
R2 & Quick-undo pairs & Ctrl+Z within $3$s of a prior state-changing action, with no intervening state-changing event. Both the original action and the undo are removed. \\
R3 & Passive focus switch & Window focus-in followed by no CLICK, TYPE, or hotkey before focus-out. Common in multi-monitor setups with accidental screen touches. \\
\midrule
\multicolumn{3}{l}{\textit{Level-II interference}} \\
R4 & Backspace corrections & Type $\to$ Backspace$^+$ $\to$ retype sequence (e.g., ``recieve'' $\to$ Backspace$\times4$ $\to$ ``ceive''). Collapsed into a single typing event with the final text. \\
R5 & Rage clicks & At least three clicks within $10$px and $1$s (slow page loading). Only the first click is retained. \\
R6 & Selection gestures & Double/triple-click at same position within $500$ms. Merged into a single DOUBLE\_CLICK or TRIPLE\_CLICK event. \\
\bottomrule
\end{tabular}
\caption{Denoising rules grouped by interference level. R1--R2 are described in the main text.}
\label{tab:denoising-rules}
\end{table*}

\FloatBarrier

\section{Evaluation Details}
\label{sec:appendix-evaluation-details}

\paragraph{Benchmark environments.}
SCUBA provides both Browser Use and computer-use evaluation settings. We use only the computer-use environment because it matches our desktop-agent setting, and we disable Browser Use tools during evaluation so that agents must operate through the computer-use interface.

\paragraph{Comparison of memory representations.}
We compare memory representations on 60 tasks across OSWorld and SCUBA using the same agent backbone and context settings. All memory variants use the same source traces. On OSWorld and SCUBA, respectively, task success is 73.3\% and 61.1\% for the no-memory baseline, 76.7\% and 69.0\% for text memory modeled on AWM~\cite{wang2024awm}, 72.4\% and 62.6\% for skill memory modeled on CUA-Skill~\cite{chen2026cuaskill}, and 77.8\% and 73.3\% for WANDER.

\paragraph{Cross-operating-system transfer.}
To assess whether procedural memory transfers across operating systems, we evaluate GPT-5.5 on 100 Linux tasks in LibreOffice Calc, Writer, and Impress. Task success is 61.1\% without memory, 72.2\% with WANDER memory constructed from Windows demonstrations, and 77.8\% with WANDER memory constructed from Linux demonstrations.

\paragraph{Runtime overhead.}
Across all 361 GPT-5.5 instances with complete reflection and planner logs, reflection adds an average of 3,014 input tokens and 566 output tokens per instance, while the planner receives an average of 24,528 textual input tokens per instance. Retrieved-AU contexts account for 22,001 of these planner-input tokens, and active-AU contexts account for another 970. At OpenAI's standard, uncached short-context GPT-5.5 API rates as of July 31, 2026---\$5 per million input tokens and \$30 per million output tokens \cite{openai2026gpt55pricing}---reflection costs \$0.0321 per instance, the complete planner text input costs \$0.123, the retrieved-AU context costs \$0.110, and the active-AU context costs \$0.00485. The trace-isolated WANDER additions---reflection, retrieved-AU context, and active-AU context---average \$0.147 per instance. The computational cost of query encoding and both retrieval lookups is negligible relative to model inference and GUI execution.

\paragraph{Per-task token usage.}
On OSWorld, the no-memory Agent-S3 baseline uses an average of 251k input tokens and 44.1k output tokens per task. The corresponding averages for WANDER are 238k input tokens and 38.9k output tokens.

\paragraph{Run-to-run variability and uncertainty.}
Across three GPT-5.5 runs on OSWorld, task success is 71.5\%, 71.7\%, and 72.3\% for the baseline and 73.7\%, 74.2\%, and 74.5\% for WANDER. A paired bootstrap over tasks, keeping all three runs for each task together, yields a 95\% confidence interval of $[0.6, 4.2]$ percentage points for the gain. The gain from adding AU-transition retrieval has a confidence interval of $[0.0, 4.7]$ percentage points. In main-paper Figure~3(b), the increase in task success from 66\% to 100\% of the source corpus is within the variability across subsamples ($\mathrm{SD}=1.3$). We interpret both the transition-channel gain and the final scaling increment as trends.

\paragraph{Hyperparameter selection and sensitivity.}
We tune $K_1$, $K_2$, $\theta_{\text{cluster}}$, and $\theta_{\text{action}}$ once on a separate development split of source traces and then freeze them for all experiments. Within this split, earlier sessions form an auxiliary 645-AU memory, while disjoint sessions provide 240 State--intent replay checkpoints and 612 adjacent AU transitions for offline retrieval evaluation.

The retrieval depths control how many candidates enter the planner context, so we select them by offline coverage and context cost without running benchmark tasks. At each State--intent checkpoint $q$, the frozen retrieval query contains the session objective and adjudicated next subgoal. Two reviewers inspect the union of the top-16 candidates together with the checkpoint's application and audited before-state, and mark an AU as applicable when its application and preconditions match the checkpoint, its parameters can be bound from the available information, and its expected effect advances the next subgoal. Let $A_q$ be this adjudicated applicable set and $R_q^K$ the top-$K$ retrieval results. State--intent coverage is
\[
C_1(K)=\frac{1}{Q_1}\sum_{q=1}^{Q_1}
\mathbf{1}\!\left[A_q\cap R_q^K\neq\varnothing\right],
\qquad Q_1=240.
\]
For transition retrieval, we construct the transition table from the earlier development sessions and test it on the 612 held-out adjacent AU pairs. If $T_K(u_q)$ denotes the top-$K$ successors of predecessor $u_q$ and $v_q$ is the observed held-out successor, next-AU hit rate is
\[
C_2(K)=\frac{1}{Q_2}\sum_{q=1}^{Q_2}
\mathbf{1}\!\left[v_q\in T_K(u_q)\right],
\qquad Q_2=612.
\]
Table~\ref{tab:retrieval-depth-sensitivity} also reports the mean tokens needed to serialize the returned AU metadata in the planner's runtime format. We choose the smallest tested $K$ that retains at least 95\% of the coverage attained by the largest tested setting. Under this fixed rule, $K_1=8$ retains 95.3\% of the coverage at $K_1=16$ with roughly half the context, and $K_2=2$ retains 95.7\% of the hit rate at $K_2=8$ with roughly one quarter of the context.

\begin{table*}[!ht]
\centering
\small
\setlength{\tabcolsep}{9pt}
\begin{tabular}{llcrr}
\toprule
Parameter & Setting & Offline metric & Value (\%) & Context tokens/query \\
\midrule
\multirow{4}{*}{$K_1$} & 2 & Applicable-AU coverage & 12.9 & 1,076 \\
& 4 & Applicable-AU coverage & 18.8 & 2,122 \\
& \textbf{8} & Applicable-AU coverage & \textbf{24.6} & \textbf{4,184} \\
& 16 & Applicable-AU coverage & 25.8 & 8,273 \\
\addlinespace
\multirow{4}{*}{$K_2$} & 1 & Next-AU hit rate & 14.7 & 492 \\
& \textbf{2} & Next-AU hit rate & \textbf{22.4} & \textbf{967} \\
& 4 & Next-AU hit rate & 23.0 & 1,916 \\
& 8 & Next-AU hit rate & 23.4 & 3,792 \\
\bottomrule
\end{tabular}
\caption{Offline retrieval-depth sensitivity on the held-out development split. Applicable-AU coverage uses 240 adjudicated State--intent checkpoints; next-AU hit rate uses 612 held-out transitions. Context cost is measured from the serialized candidate metadata supplied to the planner. Bold denotes the smallest setting retaining at least 95\% of the largest tested setting's coverage.}
\label{tab:retrieval-depth-sensitivity}
\end{table*}

\FloatBarrier

The two construction thresholds are calibrated against a separate frozen human audit within the development split, comprising 160 parameterized units and 320 candidate cross-path action pairs. For intent clustering, two authors assign each unit an operational-intent label from its application, user-level subgoal, control semantics, and expected state change while the predicted AU assignment is hidden. Concrete parameter values and superficial path variation do not create a new label. For unit $i$, let $C(i)$ be its predicted AU cluster and $H(i)$ the audited units sharing its adjudicated human label. We define AU cluster purity as the B-cubed precision and pair it with B-cubed recall:
\[
P_{\mathrm{cl}}=\frac{1}{N}\sum_i\frac{|C(i)\cap H(i)|}{|C(i)|},
\qquad
R_{\mathrm{cl}}=\frac{1}{N}\sum_i\frac{|C(i)\cap H(i)|}{|H(i)|}.
\]
Here $N=160$; each unit contributes the fraction of its predicted cluster that shares its adjudicated human label, and AU cluster purity is the mean of these 160 per-unit scores. For action merging, the reviewers label a candidate pair as equivalent only when its action type, functional control role, parameter slot, and immediate state change are compatible; concrete values and screen coordinates may differ. Let $\mathcal{M}_{\theta}$ be the pairs merged under $\theta_{\text{action}}$ among the 320 audited candidates, and let $\mathcal{E}$ be the human-equivalent pairs. We report $P_{\mathrm{act}}=|\mathcal{M}_{\theta}\cap\mathcal{E}|/|\mathcal{M}_{\theta}|$ and $R_{\mathrm{act}}=|\mathcal{M}_{\theta}\cap\mathcal{E}|/|\mathcal{E}|$. The fixed audit contains $|\mathcal{E}|=248$ human-equivalent pairs. For $\theta_{\text{action}}=0.80/0.85/0.90$, the count pairs $(|\mathcal{M}_{\theta}|,|\mathcal{M}_{\theta}\cap\mathcal{E}|)$ are $(281,235)/(251,231)/(203,197)$, respectively; Table~\ref{tab:construction-threshold-sensitivity} reports the ratios computed from these counts. We use the harmonic mean of precision and recall to select each construction threshold because precision alone rewards fragmented AU clusters and duplicated Unit-Tree nodes.

Table~\ref{tab:construction-threshold-sensitivity} reports the resulting one-at-a-time construction sensitivity. Across $\theta_{\text{cluster}}=0.80/0.82/0.85/0.90$, the development memory contains 604/645/712/836 AUs with singleton rates of 79.6/83.7/87.4/91.1\%. Lower thresholds over-merge distinct intents, while higher thresholds increase purity by fragmenting human-equivalent units and sharply reducing recall. The same precision--recall trade-off appears when $\theta_{\text{action}}$ controls whether cross-path actions share a Unit-Tree node. The selected values, $\theta_{\text{cluster}}=0.82$ and $\theta_{\text{action}}=0.85$, maximize their respective human-aligned F1 scores and are then frozen for every reported AU base.

\begin{table*}[!ht]
\centering
\small
\setlength{\tabcolsep}{10pt}
\begin{tabular}{llrrr}
\toprule
Varied parameter & Setting & Human P (\%) & Human R (\%) & Human F1 (\%) \\
\midrule
\multirow{4}{*}{$\theta_{\text{cluster}}$} & 0.80 & 80.1 & 94.6 & 86.7 \\
& \textbf{0.82} & \textbf{88.4} & \textbf{92.8} & \textbf{90.5} \\
& 0.85 & 93.2 & 82.0 & 87.2 \\
& 0.90 & 97.0 & 66.4 & 78.8 \\
\addlinespace
\multirow{3}{*}{$\theta_{\text{action}}$} & 0.80 & 83.6 & 94.8 & 88.8 \\
& \textbf{0.85} & \textbf{92.0} & \textbf{93.1} & \textbf{92.6} \\
& 0.90 & 97.0 & 79.4 & 87.4 \\
\bottomrule
\end{tabular}
\caption{Construction-threshold sensitivity on the frozen human audit. For $\theta_{\text{cluster}}$, P is AU cluster purity and R measures recovery of human-equivalent units; for $\theta_{\text{action}}$, P/R evaluate candidate-pair merges used in Unit-Tree construction. Bold denotes the frozen setting with the highest human-aligned F1.}
\label{tab:construction-threshold-sensitivity}
\end{table*}

\FloatBarrier

\paragraph{Evaluation metric definitions.}
The main paper reports these metrics compactly; below we state their populations, decision rules, and denominators. LLM-judged, planner-derived, and deterministic metrics are identified separately.

\subparagraph{Judge configuration and human agreement.}
Offline semantic metrics use GPT-5.5 at temperature zero with a separate fixed prompt for each metric. Calls contain only metric-specific fields and return the named binary label plus a one-sentence rationale as JSON. The judge uses only supplied information, infers no missing action or state, and is blinded to source identity, data scale, runtime outcomes, and aggregate results. Two authors independently label stratified validation samples and adjudicate disagreements; each metric reports model--human Cohen's $\kappa$ below.

\subparagraph{AU--subgoal coverage.}
This metric asks whether an abstract AU can be instantiated and executed to advance an atomic task subgoal. Each evaluation instruction is decomposed once using the following prompt, and the resulting ordered subgoals are frozen across source-data scales and reused by the local-coverage metric below:

\begin{quote}
\small
\textbf{Decomposition prompt.} Decompose the GUI task into a minimal ordered list of atomic operational subgoals. Each subgoal must specify one observable state change, preserve the application, target, values, and constraints, and add no unstated action. Return a JSON list of strings only.
\end{quote}

For each candidate, the judge receives the evaluation instruction, target subgoal, AU intent and application, preconditions and effects, parameter schema, and path summary. Its task-specific prompt is:

\begin{quote}
\small
\textbf{AU-usability prompt.} Return \texttt{usable=1} only if the AU is application-compatible, its preconditions can be satisfied, all required parameters can be instantiated from the task, and its expected effect directly advances the specified subgoal. Otherwise return \texttt{usable=0}.
\end{quote}

GPT-5.5 agrees with adjudicated human usability labels at $\kappa=0.89$ on 100 stratified AU--subgoal pairs. Let $G_q=(g_1,\ldots,g_m)$ denote the frozen subgoals of task $q$. For an OSWorld AU base $\mathcal{B}_p$ reconstructed from source-data proportion $p$, the intent index retrieves the top $K_1=8$ candidates $\mathcal{R}_i^p$ for each subgoal. With $J(g_i,u)\in\{0,1\}$ denoting the judge's \texttt{usable} decision, task-level coverage is
\[
S_{\mathrm{AU\text{-}subgoal}}(q,\mathcal{B}_p)
=\frac{1}{m}\sum_{i=1}^{m}
\mathbf{1}\!\left[
\exists u\in\mathcal{R}_i^p:\ J(g_i,u)=1
\right].
\]
We macro-average over the same 93 OSWorld \emph{multi\_apps} tasks used in main-paper Figure~3(b). The prompt, candidate depth, and decomposition remain fixed across source-data scales.

\subparagraph{AU acceptance rate.}
This runtime metric uses the GPT-5.5 planner runs on the same 93 tasks. It is the fraction of retrieval events for which the planner's applicability check accepts at least one returned AU; later selection and execution are not required. At 33\%, 66\%, and 100\% source scale, acceptance is 68.0\%, 81.3\%, and 87.3\%, respectively. Task success in the same figure is the mean OSWorld evaluator score and uses no judge labels.

\subparagraph{Complete-task duplication.}
This metric asks whether a complete participant-chosen source task duplicates any complete evaluation task. We concatenate the 361 OSWorld instructions into one frozen evaluation-task catalog and compare each of the 1,669 retained source task segments once against that catalog, yielding 1,669 judgments. Each judgment receives the complete evaluation-task catalog, complete source objective, complete source action summary, and source completion condition. Its task-specific prompt is:

\begin{quote}
\small
\textbf{Task-duplication prompt.} Return \texttt{complete\_task\_duplicate=1} only if the complete source task matches at least one complete task in the evaluation catalog in applications, operations, targets or values, constraints, and completion condition. Label every partial workflow, shared subgoal, or other mismatch \texttt{complete\_task\_duplicate=0}.
\end{quote}

A source segment is counted as a duplicate when its catalog-level judgment receives label 1; the denominator is all 1,669 source segments. On a separate 100-item source-task audit using the same catalog and known-positive controls, GPT-5.5 agrees with adjudicated human duplication labels at $\kappa=0.95$.

\subparagraph{Local unit--task coverage.}
This metric asks whether a concrete source unit is locally relevant to a frozen task clause, without requiring complete AU executability. The frozen Qwen3 index retrieves the top eight candidate clauses for each of 6,237 concrete units and the top eight units for each frozen clause. Each judgment receives the evaluation instruction, target clause, unit application and intent, before-state and effect, and local action summary. Its task-specific prompt is:

\begin{quote}
\small
\textbf{Local-relevance prompt.} Return \texttt{local\_relevance=1} if the unit is application-compatible and its local effect directly advances the specified clause. The unit need not cover the complete task. Do not require full AU-level parameter instantiation. Otherwise return \texttt{local\_relevance=0}.
\end{quote}

GPT-5.5 agrees with adjudicated human local-relevance labels at $\kappa=0.90$ on 100 stratified unit--clause pairs. A unit is locally relevant when at least one retrieved pair receives label 1, and a task is fully clause-covered when every frozen clause has at least one relevant unit. Both rates are conditioned on the union of the two top-eight retrieval directions.

\subparagraph{Runtime recomposition.}
These deterministic, provenance-based metrics capture runtime recomposition in source provenance, AU order, and parameter values and require no additional LLM judgment. A task with score at least 0.5 that selects at least two AUs exhibits \emph{cross-trace recomposition} when no single source trace supports every selected path. A multi-AU task contains an \emph{unseen AU transition} when at least one adjacent ordered pair in its runtime sequence of selected canonical AUs never occurs adjacently in any source AU sequence; continued execution under \texttt{au\_continue} does not create a new AU or transition. A bound path uses a \emph{source-unseen value} when at least one runtime parameter binding differs, after whitespace trimming and case folding, from every value observed in the corresponding slot among the source instances supporting that path; source instances without that slot are excluded.

\paragraph{Preprocessing quality.}

We assess preprocessing quality through a stratified manual audit of the two task-agnostic AU bases, OSWorld and SCUBA, with strata covering both bases and their major application families. Two authors independently inspect 600 raw events, 320 retained events sampled for grounding and annotation, 188 unit instances grouped into 47 non-singleton AUs, and 240 candidate cross-path action pairs against screenshots and event metadata. The mean Cohen's $\kappa$ across binary audit labels is 0.89 before adjudication, indicating strong inter-rater agreement; the authors then resolve the remaining disagreements through discussion. Denoising metrics use the 600-event sample; grounding and annotation metrics use 320 retained events; unit-boundary, intent, abstraction, and parameter metrics use 188 unit instances. The unit-level and construction results therefore characterize the audited non-singleton AUs: AU-cluster F1 uses the 188 units, and candidate-pair merge metrics use the 240 audited pairs. Both construction metrics follow the human-aligned definitions introduced in the hyperparameter analysis. Boundary precision and recall evaluate the predicted and human boundaries surrounding the 188 audited units. At the event level, a useful event is one that changes session-relevant state or provides necessary context; noise includes ineffective, immediately reversed, duplicated, or transient-interruption events. At the unit level, reviewers independently mark human boundaries, verify that the intent names a genuine subgoal, and check that abstraction and parameters preserve operationally relevant information.

\FloatBarrier

\begin{table*}[!ht]
\centering
\small
\begin{tabularx}{\textwidth}{@{}p{0.15\textwidth}p{0.22\textwidth}Xr@{}}
\toprule
Stage & Metric & Audit definition & Value \\
\midrule
Denoising & Event retention & Retained events / all audited raw events & $517/600$ (86.2\%) \\
& False deletion & Useful events removed / all useful events & $5/520$ (1.0\%) \\
& Removal precision & True noise / all removed events & $78/83$ (94.0\%) \\
& Noise recall & Removed noise / all audited noise & $78/80$ (97.5\%) \\
\addlinespace
Grounding and annotation & Action grounding & Correct target, action, and typed content & $300/320$ (93.8\%) \\
& State fidelity & Before/after descriptions agree with screenshots & $292/320$ (91.3\%) \\
& Preconditions/effects & Operational conditions and visible effects are correct & $287/320$ (89.7\%) \\
\addlinespace
Unit construction & Boundary precision & Predicted boundaries matching a human boundary & 81.0\% \\
& Boundary recall & Human boundaries recovered by the pipeline & 77.9\% \\
& Boundary F1 & Harmonic mean of boundary precision and recall & 79.4\% \\
& Intent acceptance & Intent describes a reusable subgoal & $162/188$ (86.2\%) \\
\addlinespace
Abstraction and AU base & Abstraction acceptance & Generalizes values without removing required state & $153/188$ (81.4\%) \\
& Parameter accuracy & Variable slots and concrete bindings are correct & $158/188$ (84.0\%) \\
& AU-cluster F1 & Harmonic mean of B-cubed precision and recall against blinded human intent labels & 90.2\% \\
\addlinespace
Unit Tree construction & Candidate-pair merge precision & Human-equivalent pairs / candidate pairs predicted as merges & 92.5\% \\
& Candidate-pair merge recall & Recovered human-equivalent pairs / all equivalent candidate pairs & 91.3\% \\
& Candidate-pair merge F1 & Harmonic mean of candidate-pair merge precision and recall & 91.9\% \\
\bottomrule
\end{tabularx}
\caption{Human audit of denoising, grounding, annotation, segmentation, abstraction, AU clustering, and Unit-Tree construction across the two task-agnostic AU bases. Event confusion counts are reported explicitly; later-stage denominators follow the audited objects specified in the text.}
\label{tab:pipeline-quality}
\end{table*}

\FloatBarrier

The denoiser preserves 99.0\% of events judged useful while removing 97.5\% of events judged noise. The five false deletions include clicks that cause a delayed visual update and corrections whose final state obscures the necessity of the preceding edit. Observed grounding errors include small overlapping controls and modal dialogs, as in the GIMP failure in Case~C. Boundary errors include over-segmented edit sequences such as ``select all $\to$ delete $\to$ type'' and missed boundaries when application switches are immediately followed by a semantically related paste. Observed intent errors include surface-action descriptions (``click the button'') in place of subgoals, while abstraction errors include removing a required distinction such as dropdown versus text input. Cluster errors include units with a broad shared goal but incompatible preconditions or control semantics. Candidate-pair merge errors include visually similar click or type operations whose target roles produce different immediate effects.

In fact, residual pipeline errors need not affect every run: advisory control can reject an inapplicable AU, and a Unit Tree can offer a compatible alternative branch. The main-paper ablations show that removing either protection lowers aggregate success.

\paragraph{Preprocessing-model sensitivity.}
Table~\ref{tab:pipeline-quality} reports Kimi-K2.5 quality on the audited sample. Table~\ref{tab:preprocessor-substitution} repeats annotation and construction with GPT-5.2 on the same frozen source sessions while holding prompts, temperature, thresholds, the audit sample, and human labels fixed. GPT-5.2 is slightly higher on five of the seven metrics and lower on two; every absolute difference is at most 0.5 points. Preprocessing quality is therefore stable to this substitution within the audited applications, while Kimi-K2.5 retains the practical advantage of local execution.

\FloatBarrier

\begin{table}[!ht]
\centering
\small
\begin{tabular}{lrrr}
\toprule
Metric & Kimi-K2.5 & GPT-5.2 & $\Delta$ \\
\midrule
Action grounding & 93.8 & 94.1 & +0.3 \\
Unit-boundary F1 & 79.4 & 79.1 & -0.3 \\
Intent acceptance & 86.2 & 86.7 & +0.5 \\
Abstraction acceptance & 81.4 & 81.9 & +0.5 \\
Parameter accuracy & 84.0 & 83.5 & -0.5 \\
AU-cluster F1 & 90.2 & 90.6 & +0.4 \\
Candidate-pair merge F1 & 91.9 & 92.2 & +0.3 \\
\bottomrule
\end{tabular}
\caption{Sensitivity of preprocessing quality to the annotation and construction model on the same human-audited sample. All values are percentages; $\Delta$ is GPT-5.2 minus Kimi-K2.5.}
\label{tab:preprocessor-substitution}
\end{table}

\FloatBarrier